%% file: main.tex
\pdfoutput=1
\documentclass[10pt,twocolumn,letterpaper]{article}
\usepackage{cvpr}
\usepackage{amsmath,amssymb,bm,booktabs,microtype}
\usepackage{amsthm}
\newtheorem{theorem}{Theorem}
\newtheorem{proposition}{Proposition}
\usepackage[breakable]{tcolorbox}
\definecolor{statementfill}{HTML}{F5F3FF}
\definecolor{statementborder}{HTML}{7863FF}
\tcbset{statementbox/.style={
 colback=statementfill,colframe=statementborder,
 boxrule=0.55pt,arc=2pt,boxsep=0pt,
 left=4pt,right=4pt,top=3pt,bottom=3pt,
 before skip=6pt,after skip=6pt,breakable=false
}}
\tcolorboxenvironment{theorem}{statementbox}
\tcolorboxenvironment{proposition}{statementbox}
\usepackage{algorithm}
\usepackage{algpseudocode}
\usepackage{needspace}
\usepackage{multirow,colortbl,placeins,tabularx}
\definecolor{cvprblue}{rgb}{0.21,0.49,0.74}
\usepackage[pagebackref,breaklinks,colorlinks,allcolors=cvprblue]{hyperref}

\title{Spike-driven Drifting Model for Image Generation}

\author{Wenjie Wei$^{1}$, Zijian Zhou$^{2}$, Yu Liang$^{2}$, Qinru Yang$^{2}$, Malu Zhang$^{2}$, Haizhou Li$^{1,3}$\thanks{Corresponding author}\\
$^1$National University of Singapore, \\
$^2$University of Electronic Science and Technology of China, \\
$^3$The Chinese University of Hong Kong, Shenzhen
}

\begin{document}
\maketitle
\input{sec/abstract}
\input{sec/introduction}
\input{sec/related_work}
\input{sec/preliminaries}
\input{sec/method}

\input{sec/experiments}

\FloatBarrier
\setcounter{topnumber}{99}
\section*{LLM Usage Statement}
Guided by author-provided materials and instructions, OpenAI Codex assisted with drafting, implementation checks, and visualization of recorded results. OpenAI's \texttt{image\_gen} assisted in creating Figure~\ref{fig:architecture} based on the authors' model specification and visual references. All AI-assisted outputs were reviewed and refined by the authors.
{\small
\bibliographystyle{ieeenat_fullname}
\bibliography{references}
}
\clearpage
\appendix
\numberwithin{equation}{section}
\setlength{\parfillskip}{0pt plus 0.65\columnwidth}
\setlength{\emergencystretch}{0.75em}
\finalhyphendemerits=12000\relax
\setlength{\abovedisplayskip}{7pt plus 2pt minus 3pt}
\setlength{\belowdisplayskip}{7pt plus 2pt minus 3pt}
\setlength{\abovedisplayshortskip}{3pt plus 2pt minus 1pt}
\setlength{\belowdisplayshortskip}{5pt plus 2pt minus 2pt}
\setlength{\intextsep}{8pt plus 2pt minus 2pt}
\makeatletter
\renewcommand{\paragraph}{\@startsection{paragraph}{4}{\z@}
  {6pt plus 2pt minus 1pt}{-1em}{\normalfont\normalsize\bfseries}}
\makeatother
\input{sec/appendix_proofs}
\input{sec/appendix_experimental_setup}
\end{document}

%% file: sec/abstract.tex
\begin{abstract}

Spiking neural networks (SNNs) offer a promising paradigm for energy-efficient image generation through binary spikes and event-driven computation. Recent studies have advanced SNNs' generative capabilities through diffusion modeling. However, these models rely on iterative denoising, with each iteration requiring a full network evaluation over multiple internal spiking time steps. This repeated computation incurs substantial inference costs. In this paper, we propose Spike-Drift, the first spike-driven drifting model for direct image generation. Specifically, we first construct a baseline that combines a diffusion transformer-based spiking image generator with a feature-space drifting objective. This baseline maps random noise directly to images in a single forward pass. However, we identify it suffers from an update prediction mismatch: parameter updates predicted to bring generated features closer to the drifting target may instead move them farther away, hindering effective training. To address this mismatch, we propose spike change calibration (SCC), which computes a correction matrix online using changes in input currents and output spikes across parameter updates. SCC calibrates predicted spike changes against actual changes and applies the same correction to modulate gradients during subsequent backpropagation. Experiments across multiple datasets demonstrate the effectiveness of Spike-Drift with SCC. On CelebA, our generator achieves an FID of 14.81 with 5.93M parameters, reducing FID by 23.5\% and network evaluations from 1,000 to one compared with an advanced spiking diffusion method. These results position Spike-Drift as a promising step toward energy-efficient generative modeling on resource-constrained devices.
\end{abstract}

%% file: sec/introduction.tex
\section{Introduction}
\label{sec:introduction}

Deep learning has advanced numerous fields, with deep generative models achieving remarkable progress in image synthesis~\cite{goodfellow2014gan,ho2020ddpm,rombach2022ldm}. However, many generators rely on large artificial neural network (ANN) backbones and require costly matrix operations, making deployment on resource-limited edge devices challenging~\cite{zhao2024mobilediffusion,zhang2023slow,zhang2024language,li2026sponge,li2026jeva}. In contrast, spiking neural networks (SNNs) transmit information via binary spikes and perform computation in a sparse event-driven manner~\cite{maass1997networks,zheng2025snntracker,shan2026sdtrack}, offering a promising paradigm for energy-efficient machine intelligence~\cite{roy2019towards,liang2026spikinglm}. In addition, advances in neuromorphic hardware support their efficient deployment~\cite{davies2018loihi}. These advantages motivate the use of SNNs for image generation under limited energy budgets.

To explore the potential of SNNs for image generation, researchers have adapted variational autoencoders~\cite{kamata2022fsvae}, generative adversarial networks~\cite{feng2024sgad}, and diffusion models~\cite{liu2023spikingdiffusion,cao2024sddpm} to spiking architectures. Among these approaches, spiking diffusion models have substantially improved generation quality through advances in temporal modeling and denoising network design~\cite{cao2024sdm,feng2025lateral}. However, these methods still rely on iterative denoising during inference. Each denoising step requires a full network evaluation, which in turn involves multiple internal time steps in SNNs. The sampling cost therefore accumulates across both denoising iterations and internal time steps in SNNs. Although accelerated samplers reduce network evaluations, they still require iterative sampling~\cite{song2021ddim,cao2024sdm}. This computational burden motivates spiking generators that synthesize images in a single forward pass.

Drifting models~\cite{deng2026drifting} provide a training formulation for such direct generation, enabling a generator to synthesize images from random noise in a single forward pass. Specifically, during training, a drifting field constructed from real and generated samples specifies the desired sample displacements. The generator learns to realize these displacements through parameter optimization, progressively moving its output distribution toward the data distribution. This objective can also be formulated in feature space, allowing image representations to guide training. Therefore, integrating this formulation with SNNs offers a promising approach to energy-efficient image generation. However, adapting this formulation to spiking architectures is not straightforward, as it requires both a suitable spiking generator and an effective training strategy that enables parameter updates to produce the prescribed changes in feature space.

In this paper, we introduce Spike-Drift, a spike-driven drifting model for efficient image generation with compact spiking networks in a single forward pass. Specifically, we first construct a baseline with two components: a spiking image generator based on the diffusion transformer (DiT) architecture~\cite{peebles2023dit} and a feature-space drifting training objective. This baseline maps random noise directly to images in a single forward pass. However, we find that it suffers from an update prediction mismatch: the actual feature changes induced by parameter updates may deviate from the predicted changes. This mismatch can hinder alignment with the drifting target and reduce training effectiveness. To address this issue, we propose a spike change calibration (SCC) strategy, which calibrates predicted spike changes against actual changes and uses this calibration to guide parameter updates, helping the generator realize the intended feature changes. Our main contributions are as follows:

\begin{itemize}
 \item We build a spike-driven drifting model baseline, termed Spike-Drift, that integrates a DiT-based spiking image generator with a feature-space drifting training objective. The baseline learns a direct mapping from random noise to images, enabling generation in a single forward pass.
 
 \item We find an update prediction mismatch in the baseline: parameter updates predicted to reduce the distance between generated features and the drifting target may increase it. This discrepancy may hinder the intended feature alignment and reduce the effectiveness of generator training.
 
 \item To address this mismatch, we propose spike change calibration (SCC), which computes a correction matrix online using changes in input currents and output spikes across parameter updates. This correction calibrates predicted spike changes and adjusts subsequent gradients, supporting more effective feature alignment and generator training.
  
 \item We evaluate Spike-Drift with SCC across multiple datasets. On CIFAR-10 and CelebA, our models achieve FID scores of 12.47 and 14.81 with 5.74M and 5.93M parameters, respectively. This demonstrates effective image generation with compact generators in a single complete forward pass.
\end{itemize}

%% file: sec/related_work.tex
\section{Related Work}
\label{sec:related-work}

\subsection{Image generation in ANNs}
Early ANN-based image generators include variational autoencoders (VAEs)~\cite{kingma2013vae} and generative adversarial networks (GANs)~\cite{goodfellow2014gan}. Both generate images directly through feedforward networks. Subsequently, diffusion models~\cite{ho2020ddpm} improve generation quality through iterative denoising, but require repeated network evaluations that incur substantial sampling costs. To reduce these costs, progressive distillation~\cite{salimans2022progressive} compresses pretrained sampling processes, while distribution matching distillation (DMD)~\cite{yin2024dmd} and DMD2~\cite{yin2024dmd2} distill diffusion models into one-step generators. Consistency models~\cite{song2023consistency} learn consistent mappings along probability-flow trajectories, supporting one-step generation through either distillation or standalone training.

Recent studies also develop training objectives that directly enable one-step generation without distillation. Shortcut models~\cite{frans2024shortcut} condition the network on the desired sampling step size, allowing generation in one or multiple steps. MeanFlow~\cite{geng2025meanflow} learns average velocities over time intervals, enabling one-step generation without pretraining or distillation. More recently, drifting models~\cite{deng2026drifting} shift distributional evolution to the training stage, using a drifting field constructed from real and generated samples to guide generator optimization. Once trained, the generator synthesizes images in a single forward pass. However, these one-step models are primarily built on continuous-valued ANNs and rely heavily on multiply-accumulate operations during inference. The resulting computational and energy demands complicate deployment on resource-limited edge devices~\cite{zhao2024mobilediffusion,cao2024sdm}. These limitations motivate the development of compact and computationally efficient one-step generators for edge deployment.

\subsection{Image generation in
SNNs}
With binary spikes and event-driven computation, SNNs offer a promising approach to efficient image generation~\cite{roy2019towards,cao2024sdm}. However, representing visual details with binary spikes over limited time steps remains challenging~\cite{zhan2023esvae,cao2024sddpm}. Early studies explore adversarial and variational learning to improve spiking image generation. Spiking-GAN~\cite{kotariya2021spikinggan} uses time-to-first-spike coding to extend adversarial generation to SNNs, while FSVAE~\cite{kamata2022fsvae} models Bernoulli latent variables using an autoregressive spiking network. ESVAE~\cite{zhan2023esvae} introduces reparameterizable Poisson spiking sampling to improve latent modeling without requiring an additional sampling network. SGAD~\cite{feng2024sgad} combines the Earth-Mover distance with attention-weighted decoding to reduce inconsistencies across time steps and improve generation quality.

More recent studies extend diffusion modeling to SNNs. SDDPM~\cite{cao2024sddpm} adopts a spiking U-Net for denoising, while Spiking-Diffusion~\cite{liu2023spikingdiffusion} performs diffusion in a vector-quantized discrete latent space. Subsequent studies improve network architecture and temporal modeling: SDiT~\cite{yang2024sdit} introduces a Transformer denoiser, SDM~\cite{cao2024sdm} develops a temporal-wise spiking mechanism, and adaptive lateral selection~\cite{feng2025lateral} uses learnable lateral connections to improve denoising representations. Recent ANN-to-SNN DiT conversion~\cite{fang2026ditconversion} combines multi-threshold neurons with membrane potential error feedback to reduce conversion errors caused by activation changes across denoising steps. However, these spiking diffusion models still rely on iterative denoising, with each network evaluation involving multiple internal spiking time steps~\cite{cao2024sdm,feng2025lateral}. Sampling costs therefore accumulate across both denoising iterations and internal spiking computation. To reduce this computational burden, we introduce the first spike-driven drifting model, which synthesizes images in a single complete forward pass.

%% file: sec/preliminaries.tex
\section{Preliminaries}
\label{sec:preliminaries}

\subsection{Spiking neuron model}
\label{sec:lif}
Spiking neurons accumulate synaptic inputs over time and communicate through binary spikes \cite{zhou2026smoothspike,zhang2021rectified,wei2023temporal}. Common neuron models include Hodgkin–Huxley, Izhikevich, and leaky integrate-and-fire (LIF). We adopt the LIF model for its computational efficiency~\cite{wu2019direct,fang2023spikingjelly,zhang2026eqspikelm,wei2025qp}. Its membrane integration, spike generation, and reset are described as
\begin{align}
\mathbf{h}^{\ell}[t]
&= \alpha\mathbf{v}^{\ell}[t-1]+\mathbf{i}^{\ell}[t],
\label{eq:charge}\\
\mathbf{s}^{\ell}[t]
&= \Theta\!\left(\mathbf{h}^{\ell}[t]-\vartheta\right),
\label{eq:spike}\\
\mathbf{v}^{\ell}[t]
&= \mathbf{h}^{\ell}[t]-\vartheta\mathbf{s}^{\ell}[t],
\label{eq:reset}
\end{align}
where $\alpha$ is the decay factor, and $\mathbf{i}^{\ell}[t]$ denotes the input current to layer $\ell$ at time step $t$. $\mathbf{h}^{\ell}[t]$ and $\mathbf{v}^{\ell}[t]$ denote the membrane potentials before firing and after reset, respectively. The elementwise Heaviside function $\Theta(\cdot)$ determines the binary spike output $\mathbf{s}^{\ell}[t]$: a neuron fires when its membrane potential reaches the threshold $\vartheta$. We use soft reset to preserve the residual membrane potential after firing.

\subsection{Drifting model}
\label{sec:drifting}
Drifting models guide generator training with a drifting field that specifies desired sample displacements, enabling generation in a single forward pass~\cite{deng2026drifting}. Let $G_\theta$ denote a generator that maps noise $\mathbf{z}\sim p_z$ to samples $\mathbf{x}$, i.e., $\mathbf{x}=G_\theta(\mathbf{z})$. The generator parameters $\theta$ are optimized to match the generated distribution $q_\theta$ to the data distribution $p$.

The drifting field combines attraction toward real data with repulsion from generated samples. To quantify these interactions, we consider displacements $\mathbf{y}-\mathbf{x}$ from each generated sample $\mathbf{x}$ to reference samples $\mathbf{y}\sim r$, where $r=p$ for real samples and $r=q_\theta$ for generated samples. The kernel-weighted mean displacement is
\begin{equation}
\mathbf{m}_r(\mathbf{x})=
\frac{\mathbb{E}_{\mathbf{y}\sim r}\!\left[k(\mathbf{x},\mathbf{y})(\mathbf{y}-\mathbf{x})\right]}
{\mathbb{E}_{\mathbf{y}\sim r}\!\left[k(\mathbf{x},\mathbf{y})\right]},
\label{eq:mean-shift}
\end{equation}
where $k(\mathbf{x},\mathbf{y})=\exp(-\|\mathbf{x}-\mathbf{y}\|_2/\tau)$ is a similarity kernel with temperature $\tau>0$. The drifting field is then defined as
\begin{equation}
\mathbf{V}_{p,q_\theta}(\mathbf{x})
=\mathbf{m}_p(\mathbf{x})-\mathbf{m}_{q_\theta}(\mathbf{x}).
\label{eq:drifting-field}
\end{equation}
When $p=q_\theta$, the two terms cancel and the field vanishes. In practice, the expectations are estimated using minibatches.

To realize these displacements, the generator minimizes
\begin{equation}
\mathcal{L}_{\mathrm{drift}}(\theta)
=\mathbb{E}_{\mathbf{z}\sim p_z}\!\left[
\left\|\mathbf{x}-\operatorname{sg}\!\left(
\mathbf{x}+\mathbf{V}_{p,q_\theta}(\mathbf{x})
\right)\right\|_2^2\right],
\label{eq:drift-loss}
\end{equation}
where $\operatorname{sg}(\cdot)$ is stop-gradient and ensures gradients flow only through the prediction $\mathbf{x}$. For image generation, the field and objective can be defined in the feature space of a fixed pretrained encoder. This encoder is used only during training.

%% file: sec/method.tex
\section{Method}
\label{sec:method}
We first construct a spike-driven drifting baseline by combining a spike-driven image generator with a feature-space drifting objective (Sec.~\ref{sec:baseline}). Then, we reveal this baseline suffers from update prediction mismatch (Sec.~\ref{sec:challenge}). To address this issue, we propose a spike change calibration strategy to help the generator realize the intended feature changes (Sec.~\ref{sec:octc}).

\subsection{Spike-driven drifting model baseline}
\label{sec:baseline}
We first construct a DiT-like spiking image generator that maps random noise $\mathbf z\sim p_z$ and conditioning inputs $c$ directly to images $\mathbf x=G_\theta(\mathbf z,c)$. We then train this spiking generator with a feature-space drifting objective to obtain our baseline.

\begin{figure*}[t]
 \centering
 \includegraphics[width=1\textwidth]{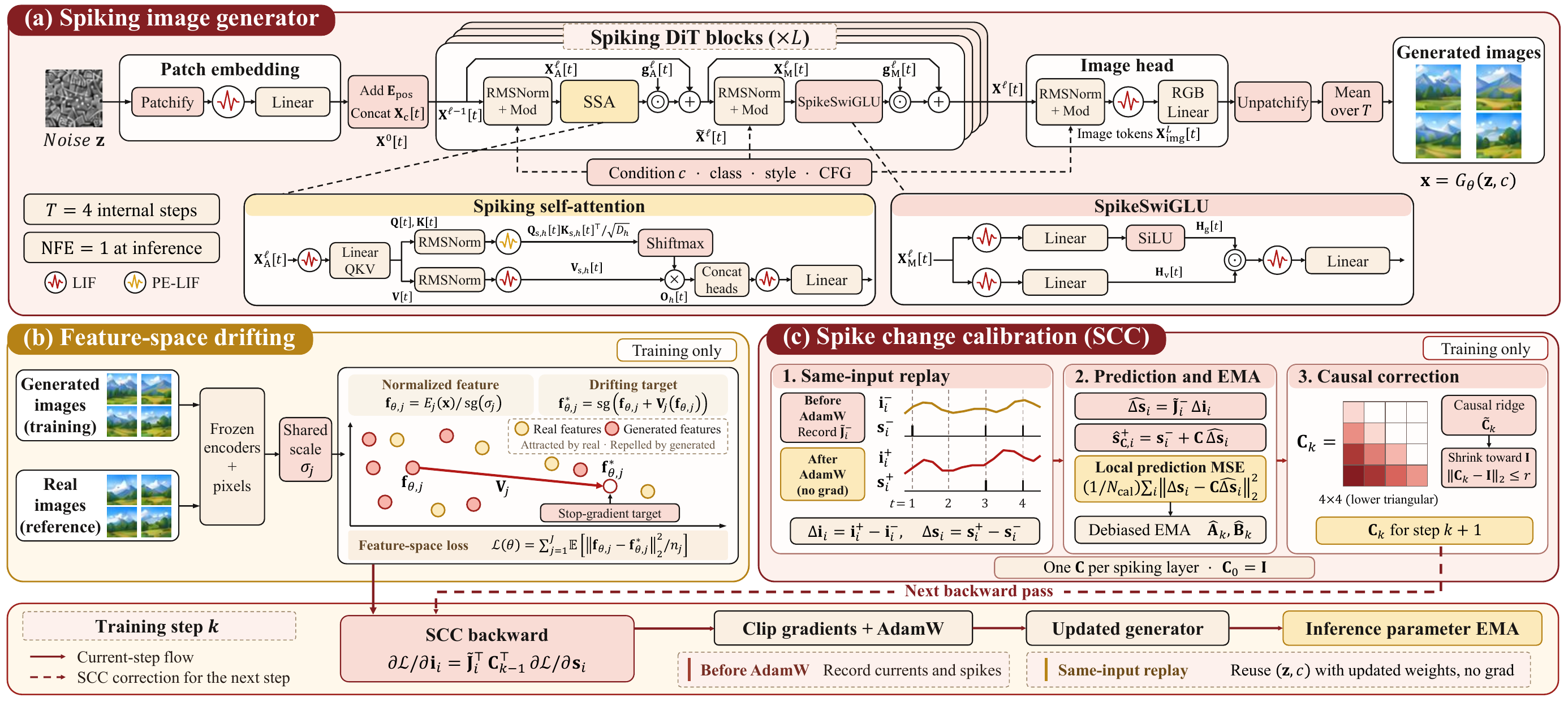}
 \caption{\textbf{Overview of Spike-Drift.} (a) A DiT-like spiking generator produces images in a single forward pass. (b) Feature-space drifting constructs stop-gradient targets from real and generated features. (c) SCC uses current and spike changes across parameter updates to compute a layerwise correction for subsequent backpropagation. Red and gold waveforms denote LIF and PE-LIF neurons, respectively.}
 \label{fig:architecture}
\end{figure*}

\paragraph{DiT-like spiking image generator.}
The generator follows the DiT architecture~\cite{peebles2023dit} and consists of three components: patch embedding, $L$ spiking DiT blocks, and an image head, as shown in Fig.~\ref{fig:architecture}. Patch embedding divides the input noise into non-overlapping $P\times P$ patches and flattens each patch to form $\mathbf Z\in\mathbb R^{N_{\mathrm{img}}\times d}$, where $N_{\mathrm{img}}$ is the number of patches and $d$ is the flattened patch dimension. We keep the noise patches fixed across internal spiking time steps, with $\mathbf Z[t]=\mathbf Z$, and compute the patch embeddings as
\begin{align}
\mathbf X_{\mathrm e}[t] &= \operatorname{Linear}\!\left(\operatorname{LIF}(\mathbf Z[t])\right)+\mathbf E_{\mathrm{pos}},
\label{eq:baseline-embedding}\\
\mathbf X^0[t] &= \operatorname{Concat}\!\left(\mathbf X_{\mathrm c}[t],\mathbf X_{\mathrm e}[t]\right),
\label{eq:baseline-concat}
\end{align}
where $\mathbf E_{\mathrm{pos}}\in\mathbb R^{N_{\mathrm{img}}\times D}$ is a learned positional embedding, and $\operatorname{LIF}(\cdot)$ follows the dynamics in Sec.~\ref{sec:lif}. The condition $c$ comprises a class label, a discrete style code, and a classifier-free guidance scale. It is encoded into $N_{\mathrm c}$ condition tokens $\mathbf X_{\mathrm c}[t]$, which are concatenated with image tokens $\mathbf X_{\mathrm e}[t]$ to form $\mathbf X^0[t]\in\mathbb R^{N\times D}$, where $N=N_{\mathrm{img}}+N_{\mathrm c}$. The condition $c$ also modulates features in the DiT blocks and image head.

After patch embedding, the token sequence passes through \(L\) spiking DiT blocks. Each block contains spiking self-attention (\texttt{SSA}) and spiking SwiGLU (\texttt{SpikeSwiGLU}) branches, both using conditional modulation and gated residual connections. The \(\ell\)-th spiking DiT block is defined as
\begin{align}
&\mathbf X_{\mathrm A}^{\ell}[t] = (\mathbf 1+\mathbf a_{\mathrm A}^{\ell}[t])\!\odot\!\operatorname{RMSNorm}(\mathbf X^{\ell-1}[t])\!+\!\mathbf d_{\mathrm A}^{\ell}[t],
\label{eq:block-attn-input}\\
&\widetilde{\mathbf X}^{\ell}[t] = \mathbf X^{\ell-1}[t]+\mathbf g_{\mathrm A}^{\ell}[t]\odot\operatorname{SSA}(\mathbf X_{\mathrm A}^{\ell}[t]),
\label{eq:block-attn-update}\\
&\mathbf X_{\mathrm M}^{\ell}[t] = (\mathbf 1+\mathbf a_{\mathrm M}^{\ell}[t])\!\odot\!\operatorname{RMSNorm}(\widetilde{\mathbf X}^{\ell}[t])\!+\!\mathbf d_{\mathrm M}^{\ell}[t],
\label{eq:block-swiglu-input}\\
&\mathbf X^{\ell}[t] = \widetilde{\mathbf X}^{\ell}[t]+\mathbf g_{\mathrm M}^{\ell}[t]\odot\operatorname{SpikeSwiGLU}(\mathbf X_{\mathrm M}^{\ell}[t]),
\label{eq:baseline-block}
\end{align} 
where $\mathbf a,\mathbf d,\mathbf g$ are condition-dependent vectors for scaling, shifting, and residual gating, respectively. $\odot$ denotes elementwise multiplication, and $\mathbf 1$ is an all-ones vector. $\mathbf X_{\mathrm A}^{\ell}[t]$ and $\mathbf X_{\mathrm M}^{\ell}[t]$ is the modulated inputs to \texttt{SSA} and \texttt{SpikeSwiGLU}, respectively.
For \texttt{SSA}, it models token dependencies using binary queries, keys, and values. It is defined as
\begin{align}
&\relax[\mathbf Q[t],\mathbf K[t],\mathbf V[t]]
=\operatorname{Linear}\!\left(\operatorname{LIF}(\mathbf X[t])\right),
\label{eq:baseline-qkv}\\
&\mathbf O_h[t]
=\operatorname{Shiftmax}\!\left(
\frac{\mathbf Q_{\mathrm s,h}[t]\mathbf K_{\mathrm s,h}[t]^\top}{\sqrt{D_h}}
\right)\mathbf V_{\mathrm s,h}[t],
\label{eq:baseline-attention}\\
&\operatorname{SSA}(\mathbf X[t])=\operatorname{Linear}\!\left(
\operatorname{LIF}\!\left(\operatorname{Concat}_h(\mathbf O_h[t])\right)\right).
\label{eq:baseline-attention-output}
\end{align}
where \(h\) indexes attention heads of width \(D_h\). Q/K use PE-LIF with 2D position-dependent thresholds~\cite{zhou2026spe}, while V uses ordinary LIF. We use base-2 Shiftmax to normalize the attention weights and support efficient hardware implementation~\cite{li2023vit}. The head outputs are then concatenated and linearly projected.
For \texttt{SpikeSwiGLU}, it transforms token features through multiplicative gating. Its two branches and output projection are computed as
\begin{align}
&\mathbf H_{\mathrm g}[t]
=\operatorname{SiLU}\!\left(\operatorname{Linear}(\operatorname{LIF}(\mathbf X[t]))\right),
\label{eq:baseline-swiglu-gate}\\
&\mathbf H_{\mathrm v}[t]
=\operatorname{Linear}(\operatorname{LIF}(\mathbf X[t])),
\label{eq:baseline-swiglu-value}\\
&\operatorname{SpikeSwiGLU}(\mathbf X[t])
\!=\!\operatorname{Linear}\!\left(\operatorname{LIF}(\mathbf H_{\mathrm g}[t]\!\odot\!\mathbf H_{\mathrm v}[t])\right),
\label{eq:baseline-swiglu}
\end{align}
where $\mathbf H_{\mathrm g}[t]$ and $\mathbf H_{\mathrm v}[t]$ denote the gate and value features, respectively. All three linear projections receive binary spikes.

After the final spiking DiT block, the image head normalizes the image tokens and applies condition-dependent scaling and shifting. A LIF-Linear projection then maps each token to $3P^2$ RGB values, which are reassembled into an image in their spatial order. The generator output is the temporal average of these image predictions:
\begin{equation}
\mathbf x=\frac{1}{T}\sum_{t=1}^{T}\operatorname{Head}(\mathbf X_{\mathrm{img}}^L[t],c),
\label{eq:readout}
\end{equation}
where $\mathbf X_{\mathrm{img}}^L[t]$ denotes the final image tokens, and $T$ is the number of spiking time steps in one complete forward pass.

\paragraph{Feature-space drifting objective.}
We train the spiking generator from random initialization with supervision from $J$ groups of pretrained encoder features and pixel representations. For group $j$, the normalized generated feature is $\mathbf f_{\theta,j}=\frac{E_j(\mathbf x)}{\operatorname{sg}(\sigma_j)}$, where $E_j$ denotes the feature mapping and $\sigma_j>0$ is a normalization scale shared by real and generated features. Following Sec.~\ref{sec:drifting}, we construct a drifting field $\mathbf V_j$ from the normalized real and generated features in each group. The generator minimizes the mean squared errors to the drifting targets, summed across groups:
\begin{equation}
\mathcal L(\theta)=\sum_{j=1}^{J}\mathbb E\!\left[\frac{\left\|\mathbf f_{\theta,j}-\operatorname{sg}\!\left(\mathbf f_{\theta,j}+\mathbf V_j(\mathbf f_{\theta,j})\right)\right\|_2^2}{n_j}\right],
\label{eq:feature-drift-loss}
\end{equation}
where $n_j$ is the number of elements in the $j$-th feature vector, and the expectation is over noise and conditioning inputs. We keep the encoder parameters fixed and use gradients with respect to the generated images to update the generator.

\subsection{Update prediction mismatch in the baseline}
\label{sec:challenge}

The drifting objective specifies a target displacement for each feature. However, we observe that, in the proposed Spike-Drift baseline, parameter updates predicted to reduce the distance to the drifting target can instead increase it. We examine this update prediction mismatch by comparing predicted and actual changes under the same update.

\begin{figure}[t]
 \centering
 \includegraphics[width=0.485\textwidth]{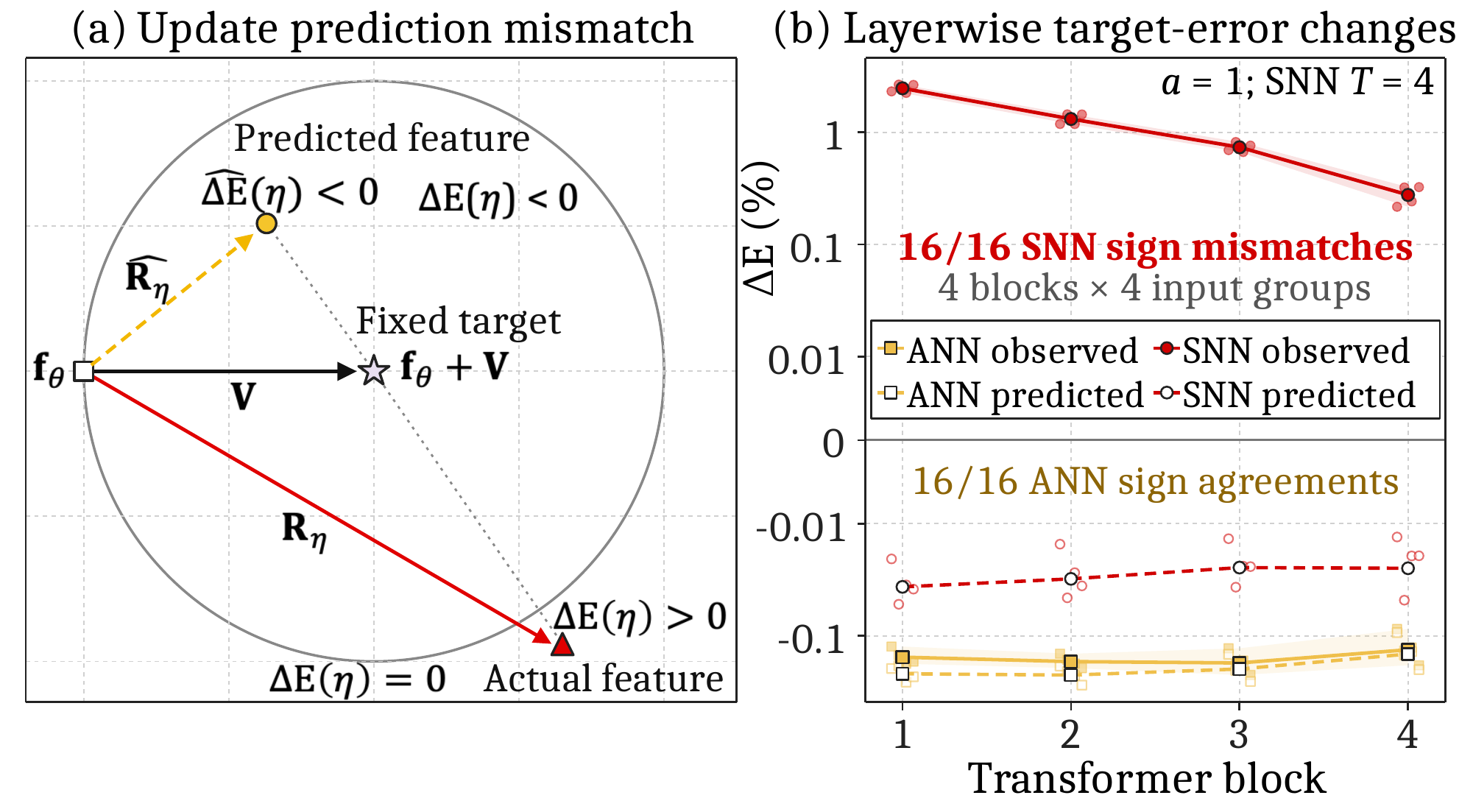}
 \caption{Update prediction mismatch. (a) The schematic illustrates that a parameter update \(\eta\Delta\theta\) may increase target error despite a predicted decrease. (b) Blockwise experiments demonstrate this mismatch across all tested SNN blocks.}
 \label{fig:response}
\end{figure}

We first examine how a parameter update changes the generated features and their distance to the drifting target actually. Specifically, we concatenate the scaled feature vectors $\frac{\mathbf f_{\theta,j}}{\sqrt{n_j}}$ across groups to form $\mathbf f_\theta$ and their displacements $\frac{\mathbf V_j(\mathbf f_{\theta,j})}{\sqrt{n_j}}$ to form $\mathbf V$, assuming $\mathbf V\neq0$. This scaling preserves the $\frac{1}{n_j}$ weighting in Eq.~\eqref{eq:feature-drift-loss}. For a parameter increment $\Delta\theta$ scaled by $\eta>0$, the actual feature displacement is
\begin{equation}
\mathbf R_\eta=\mathbf f_{\theta+\eta\Delta\theta}-\mathbf f_\theta.
\label{eq:actual-response}
\end{equation}
We use the same noise and conditioning inputs before and after the update, keeping the feature scales $\sigma_j$ and the pre-update drifting target $\mathbf f_\theta+\mathbf V$ fixed. To assess whether the resulting displacement brings the feature closer to this target, we measure their squared distance, which we call the target error. This error is $\|\mathbf V\|_2^2$ before the update and $\|\mathbf R_\eta-\mathbf V\|_2^2$ afterward. The relative change in target error is therefore
\begin{equation}
\Delta \mathrm{E}(\eta)=
\frac{\|\mathbf R_\eta-\mathbf V\|_2^2-\|\mathbf V\|_2^2}
{\|\mathbf V\|_2^2}.
\label{eq:target-error}
\end{equation}
This equation gives $\Delta\mathrm E(\eta)=0$ when $\|\mathbf R_\eta-\mathbf V\|_2=\|\mathbf V\|_2$, meaning that the feature remains at its pre-update distance from the target. In Fig.~\ref{fig:response}(a), this condition defines a circle centered at $\mathbf f_\theta+\mathbf V$ with radius $\|\mathbf V\|_2$, which passes through the pre-update feature $\mathbf f_\theta$. Updated features inside the circle are closer to the target and have $\Delta\mathrm E(\eta)<0$, while those outside are farther away and have $\Delta\mathrm E(\eta)>0$. If the predicted feature lies inside the circle but the actual feature lies outside, an update prediction mismatch occurs.

We then derive first-order predictions of the feature displacement and target-error change from the pre-update network. We begin with a smooth feature map.
\begin{theorem}[First-order prediction]
\label{thm:first-order-response}
Suppose the feature map has a locally Lipschitz Jacobian $\mathbf J_\theta=\frac{\partial\mathbf f_\theta}{\partial\theta}$ near $\theta$. For fixed $\Delta\theta$ and $\mathbf V\neq0$, as $\eta\to0^+$,
\begin{align}
\mathbf R_\eta
&=\eta\mathbf J_\theta\Delta\theta+O(\eta^2),
\label{eq:taylor-response}\\
\Delta\mathrm E(\eta)
&=-\frac{2\eta\langle\mathbf V,\mathbf J_\theta\Delta\theta\rangle}
{\|\mathbf V\|_2^2}+O(\eta^2).
\label{eq:taylor-target-error}
\end{align}
\end{theorem}
\noindent The proof follows from Taylor expansion and is given in Appendix~\ref{app:first-order-proof}. In the Spike-Drift baseline, we use surrogate gradients~\cite{gygax2024surrogate} to enable end-to-end training through the non-differentiable spike function. Composing these surrogate derivatives with the other network derivatives yields the surrogate feature Jacobian $\widetilde{\mathbf J}_\theta$, whose transpose propagates feature gradients to the generator parameters. We use this same Jacobian to predict the feature displacement as $\widehat{\mathbf R}_\eta=\eta\widetilde{\mathbf J}_\theta\Delta\theta$. Following the first-order form in Theorem~\ref{thm:first-order-response}, we define the predicted relative change in target error as
\begin{equation}
\widehat{\Delta\mathrm E}(\eta)=
-\frac{2\eta\langle\mathbf V,\widetilde{\mathbf J}_\theta\Delta\theta\rangle}
{\|\mathbf V\|_2^2}.
\label{eq:predicted-target-error}
\end{equation}
We compare this prediction with the measured change $\Delta\mathrm E(\eta)$ under the same parameter update, inputs, and fixed target. If $\widehat{\Delta\mathrm E}(\eta)<0$ but $\Delta\mathrm E(\eta)>0$, an update prediction mismatch occurs, as illustrated in Fig.~\ref{fig:response}(a).

To assess the agreement between first-order predictions and measured target-error changes, we conduct experiments on class-conditional CIFAR-10 using the DiT-based Spike-Drift baseline ($T=4$) and a continuous-valued ANN generator. Each trial applies one Transformer block's slice of the full AdamW update at $\eta=1$, keeping the other parameters and the drifting target fixed. As shown in Fig.~\ref{fig:response}(b), the ANN predictions and measurements are both negative across four blocks and four input groups. However, for the Spike-Drift baseline, the predictions indicate an error decrease ($\widehat{\Delta\mathrm E}(1)<0$), while the measurements show an increase ($\Delta\mathrm E(1)>0$) in all 16 block-input combinations. This mismatch shows that the surrogate prediction can indicate progress toward the drifting target, but the actual update moves features farther away. Such errors can hinder feature alignment and reduce training effectiveness.

\subsection{Spike change calibration strategy}
\label{sec:octc}
The update prediction mismatch in Sec.~\ref{sec:challenge} arises because surrogate gradients in SNNs cannot fully capture discrete spike changes. Specifically, first-order predictions based on these derivatives correspond to a locally differentiable soft spike mapping, where a small current change can produce a predicted spike change close to \(0\). However, the generator's actual forward computation uses binary hard spikes. When a neuron’s membrane potential is near the firing threshold, the same small current change can switch a spike from \(0\) to \(1\) or vice versa, producing an actual change of \(1\) or \(-1\). This difference can propagate through the network, causing the actual feature displacement to deviate from its prediction. As a result, a parameter update predicted to reduce the target error may instead increase it. To mitigate this mismatch, we propose SCC in training to calibrate current surrogate gradients using previously observed spike changes.

We illustrate how SCC works through the calibration of a single spiking neuron \(i\). For a given change in its input current, we first predict the corresponding spike change. Let \(\mathbf i_i\in\mathbb R^T\) and \(\mathbf s_i\in\{0,1\}^T\) denote its input current and output spike trains over \(T\) time steps. To obtain this prediction, we use the current-to-spike surrogate Jacobian \(\widetilde{\mathbf J}_i\in\mathbb R^{T\times T}\), whose rows index spike outputs and columns index input currents. This matrix follows the same derivative rules as \(\widetilde{\mathbf J}_\theta\) in Sec.~\ref{sec:challenge}, but describes the relation within a single neuron. The following proposition gives this first-order prediction.

\begin{proposition}[First-order spike prediction]
\label{prop:native-response}
Consider a recorded computation of neuron $i$, with its parameters, thresholds, initial state, and backward rule held fixed. Suppose the surrogate spike derivatives are locally Lipschitz. Then there exists a locally differentiable soft spike mapping $\widetilde{\operatorname{LIF}}_i$ with a locally Lipschitz Jacobian, such that $\widetilde{\operatorname{LIF}}_i(\mathbf i_i)=\mathbf s_i$ and $\left.\frac{\partial\widetilde{\operatorname{LIF}}_i(\mathbf u)}{\partial\mathbf u}\right|_{\mathbf u=\mathbf i_i}=\widetilde{\mathbf J}_i$. The matrix $\widetilde{\mathbf J}_i$ is lower triangular, and its transpose reproduces the original neuron backward computation. As the input current perturbation $\delta\mathbf i_i\to0$,
\begin{equation}
\widetilde{\operatorname{LIF}}_i(\mathbf i_i+\delta\mathbf i_i)-\mathbf s_i
=\widetilde{\mathbf J}_i\delta\mathbf i_i
+O\!\left(\|\delta\mathbf i_i\|_2^2\right).
\label{eq:native-jacobian}
\end{equation}
\end{proposition}
\noindent The construction and proof are given in Appendix~\ref{app:native-response-proof}. The left side of Eq.~\eqref{eq:native-jacobian} describes the soft spike output change under an input current perturbation \(\delta\mathbf i_i\). We define \(\widehat{\delta\mathbf s}_i=\widetilde{\mathbf J}_i\delta\mathbf i_i\) as the first-order spike change prediction before calibration. Thus, the predicted spike output is \(\mathbf s_i+\widehat{\delta\mathbf s}_i\). We calibrate this prediction using observed hard spike changes.

The predicted spike outputs often differ from the actual outputs. SCC therefore introduce a correction matrix \(\mathbf C\in\mathbb R^{T\times T}\) to align predicted and observed spike outputs after each parameter update. Before an update, we record the input currents \(\mathbf i_i^-\), spikes \(\mathbf s_i^-\), and surrogate Jacobian \(\widetilde{\mathbf J}_i^-\) for neuron \(i\). After the update, we run the generator again with the same noise and conditioning inputs, without computing gradients, to obtain \(\mathbf i_i^+\) and \(\mathbf s_i^+\). Superscripts \(-\) and \(+\) denote values before and after the update, respectively. The actual changes are \(\Delta\mathbf i_i=\mathbf i_i^+-\mathbf i_i^-\) and \(\Delta\mathbf s_i=\mathbf s_i^+-\mathbf s_i^-\). Based on Eq.~\eqref{eq:native-jacobian}, we predict the spike change $\widehat{\Delta\mathbf s}_i$ and adjust it with \(\mathbf C\) to obtain the calibrated spike output prediction:
\begin{equation}
\widehat{\Delta\mathbf s}_i=\widetilde{\mathbf J}_i^-\Delta\mathbf i_i,
\quad
\widehat{\mathbf s}_{\mathbf C,i}^+=\mathbf s_i^-+\mathbf C\widehat{\Delta\mathbf s}_i.
\label{eq:calibrated-spike-output}
\end{equation}
Each spiking layer maintains its own \(\mathbf C\). We fit the calibrated output \(\widehat{\mathbf s}_{\mathbf C,i}^+\) to the observed output \(\mathbf s_i^+\). Since both contain $\mathbf s_i^-$, this is equivalent to fitting the calibrated change \(\mathbf C\widehat{\Delta\mathbf s}_i\) to the actual change \(\Delta\mathbf s_i\). For $N_{\mathrm{cal}}$ neurons used for calibration in the layer, the unconstrained objective is
\begin{equation}
\mathbf C_{\mathrm{LS}}
=\underset{\mathbf C}{\arg\min}\;\frac{1}{N_{\mathrm{cal}}}
\sum_{i=1}^{N_{\mathrm{cal}}}
\left\|\Delta\mathbf s_i-\mathbf C\widehat{\Delta\mathbf s}_i\right\|_2^2.
\label{eq:basic-calibration}
\end{equation}
When $\mathbf C=\mathbf I$, the calibrated prediction reduces to the original prediction. Notably, the predicted outputs in Eq.~\eqref{eq:calibrated-spike-output} are real-valued estimates used for calibration; the generator’s forward computation still produces binary spikes.
SCC uses the same correction matrix \(\mathbf C\) in backpropagation. The original neuron computes the input current gradient as \(\widetilde{\mathbf J}_i^\top\frac{\partial\mathcal L}{\partial\mathbf s_i}\). In SCC, \(\mathbf C\) is fixed during each backward pass, and the calibrated local current-to-spike prediction matrix is \(\mathbf C\widetilde{\mathbf J}_i\). The input current gradient is therefore computed as
\begin{equation}
\frac{\partial\mathcal L}{\partial\mathbf i_i}
=\left(\mathbf C\widetilde{\mathbf J}_i\right)^\top
\frac{\partial\mathcal L}{\partial\mathbf s_i}
=\widetilde{\mathbf J}_i^\top\mathbf C^\top
\frac{\partial\mathcal L}{\partial\mathbf s_i}.
\label{eq:corrected-vjp}
\end{equation}
Eq.~\eqref{eq:corrected-vjp} shows that \(\mathbf C^\top\) modulates the incoming spike gradient before the original backward computation. In our SCC, the matrix \(\mathbf C\) is computed by fitting predicted spike changes to observed changes, rather than updated by the generator optimizer. This allows observed spike changes to guide subsequent gradient computations and parameter updates.

We now explain how to compute the correction matrix during training. The least-squares solution in Eq.~\eqref{eq:basic-calibration} can be computed from two statistics of the predicted and actual spike changes. At iteration $k$, we define
\begin{equation}
\mathbf A_k=\frac{1}{N_{\mathrm{cal}}}\sum_i
\widehat{\Delta\mathbf s}_i\widehat{\Delta\mathbf s}_i^\top,\;
\mathbf B_k=\frac{1}{N_{\mathrm{cal}}}\sum_i
\Delta\mathbf s_i\widehat{\Delta\mathbf s}_i^\top.
\label{eq:calibration-moments}
\end{equation}
Setting the derivative of the objective in Eq.~\eqref{eq:basic-calibration} with respect to \(\mathbf C\) to zero gives \(\mathbf C_{\mathrm{LS}}\mathbf A_k=\mathbf B_k\). If \(\mathbf A_k\) is invertible, the unconstrained solution is \(\mathbf C_{\mathrm{LS}}=\mathbf B_k\mathbf A_k^{-1}\). Thus, these two statistics determine the fit. To reduce minibatch variation, we maintain their exponential moving averages (EMA), initialized with \(\bar{\mathbf A}_0=\bar{\mathbf B}_0=\mathbf0\):
\begin{equation}
\bar{\mathbf A}_k=\rho\bar{\mathbf A}_{k-1}+(1-\rho)\mathbf A_k,\;
\bar{\mathbf B}_k=\rho\bar{\mathbf B}_{k-1}+(1-\rho)\mathbf B_k,
\label{eq:ema-moments}
\end{equation}
where \(0\leq\rho<1\) controls the weight of past observations. We divide both averages by \(1-\rho^k\) to correct for zero initialization. In practice, we use the corrected statistics in place of \(\mathbf A_k\) and \(\mathbf B_k\) to fit a lower-triangular \(\mathbf C\) with regularization toward \(\mathbf I\). We then bound the correction magnitude. These constraints preserve temporal causality and limit large adjustments when observations are limited. The constrained objective and solution are detailed in Appendix~\ref{app:calibration-solve}. We summarize the complete training procedure of Spike-Drift with SCC in Algorithm~\ref{alg:octc} in Appendix~\ref{app:training-procedure}.

%% file: sec/experiments.tex
\section{Experiments}
\label{sec:experiments}

In this section, we evaluate the effectiveness and efficiency of Spike-Drift on three datasets: CIFAR-10, CelebA, and LSUN Bedroom. \textit{First}, we compare our approach with existing methods in generation quality, model size, and sampling cost. \textit{Second}, we conduct ablation studies to validate the SCC strategy and its key design components, and analyze the effect of calibration on spike change prediction across network layers and internal time steps. \textit{Finally}, we assess the theoretical inference energy consumption of the model. Detailed experimental settings are provided in Appendix~\ref{sec:experimental-setup}.

\subsection{Comparison with existing methods}

The Spike-Drift generator uses four spiking DiT blocks with $T=4$ and is trained with SCC. We perform class-conditional generation at $32\!\times\!32$ resolution on CIFAR-10 and unconditional generation at $64\times64$ on CelebA and LSUN Bedroom. We compare our method with ANN and SNN generators. Detailed settings are provided in Appendix~\ref{sec:experimental-setup}.

\paragraph{Quantitative comparison.} We first compare the quantitative results of Spike-Drift and existing methods on the three datasets. As shown in Table~\ref{tab:generation-comparison}, our method achieves the lowest FID among the compared SNN methods on all three datasets. On CIFAR-10, Spike-Drift achieves a FID of $12.47$ and an IS of $8.587$ with $5.74$M parameters. Compared with SDDPM with TSM~\cite{cao2024sdm} at $T=4$, the parameter count decreases by about $91.0\%$, while FID decreases from $18.57$ to $12.47$. Compared with SD + ALS~\cite{feng2025lateral}, our method achieves a slightly lower FID ($12.47$ versus $12.81$), while reducing NFE from $1000$ to $1$. On CelebA and LSUN Bedroom, our $5.93$M-parameter generators achieve FIDs of $14.81$ and $12.52$, respectively, compared with $19.35$ and $29.77$ for SD + ALS~\cite{feng2025lateral}. The CelebA FID reduction is $23.5\%$. These results demonstrate competitive generation quality across tasks with compact spiking generators and a single forward pass.

\input{sec/quantitative_table}

\begin{figure}[t]
 \centering
 \includegraphics[width=0.95\columnwidth]{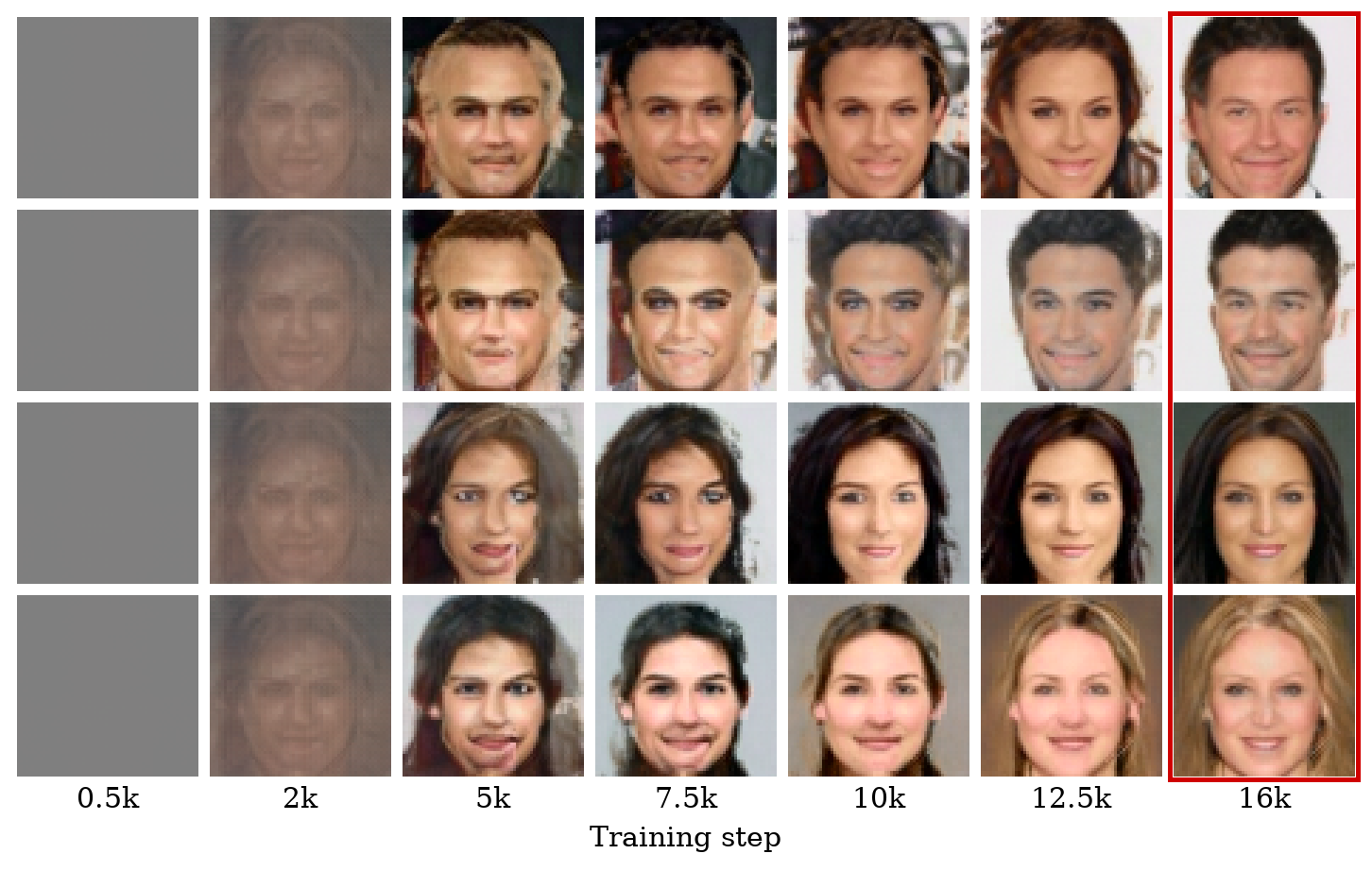}
 \caption{\textbf{Training evolution on CelebA.} Each row uses fixed noise and style codes; columns show checkpoints from 0.5k to 16k updates. The red box marks the final checkpoint. All images are generated with $T=4$ and NFE$=1$.}
 \label{fig:training-evolution}
 \vspace{-0.3cm}
\end{figure}

\paragraph{Training evolution.} We then visualize images generated by Spike-Drift at different training checkpoints on CelebA, using fixed noise and style codes. As shown in Figure~\ref{fig:training-evolution}, with fixed noise and style codes, outputs progress from nearly uniform images to coarse face layouts at 2k updates and recognizable facial features by 5k. Later checkpoints show changes in facial contours, hair boundaries, and shading. These results illustrate how facial structure emerges during training, with each image generated in a single forward pass.

\subsection{Ablation studies}
\label{sec:ablation}

We first evaluate the contributions of SCC and its key designs to generation quality through ablation studies, then analyze how calibration matrix affects spike change prediction across network layers and internal SNN time steps. All experiments use CIFAR-10, with detailed settings in Appendix~\ref{sec:experimental-setup}.

\input{sec/ablation_results}

\input{sec/calibration_response_results}

\subsection{Analysis of energy consumption}
\label{sec:energy-comparison}
We finally compare Spike-Drift and SDDPM with TSM~\cite{cao2024sdm} in terms of generation quality and theoretical inference energy on CIFAR-10. We estimate energy from MAC and AC counts following Spikingformer~\cite{zhou2023spikingformer}, including the internal time steps $T$ and NFE required to generate one image. Detailed calculations are provided in Appendix~\ref{app:energy-protocol}. As shown in Table~\ref{tab:inference-energy}, at $T=4$, Spike-Drift achieves an IS of $8.587$ and a FID of $12.47$, outperforming SDDPM on both metrics. Its theoretical energy per image is $1.037$\,mJ, compared with $10{,}970$\,mJ for SDDPM. Spike-Drift requires one network evaluation, whereas SDDPM uses 1000 sampling steps. These results show that Spike-Drift achieves better generation quality with lower theoretical energy for complete image generation.

\input{sec/energy_results}

%% file: sec/quantitative_table.tex
\begin{table}[t]
 \centering
 \newcommand{\sddatasetline}{\noalign{\vskip1pt\hbox to \columnwidth{\color{black!55}\leaders\hbox{\rule{2pt}{0.3pt}\hspace{2pt}}\hfill}\vskip2pt}}
 \definecolor{sdcheckgreen}{HTML}{167A24}
 \definecolor{sdcrossred}{HTML}{C51B1D}
 \newcommand{\sdcheck}{{\color{sdcheckgreen}\usefont{U}{pzd}{m}{n}\char51}}
 \newcommand{\sdcross}{{\color{sdcrossred}\usefont{U}{pzd}{m}{n}\char55}}
 \newcommand{\sdemph}[1]{\textcolor{black}{\textbf{#1}}}
 \caption{Comparison with related work in generation quality, model size, and sampling cost. NFE counts complete network evaluations; $T$ is SNN steps. SP denotes generation in a single forward pass.}
 \label{tab:generation-comparison}
 \small
 \setlength{\tabcolsep}{1.4pt}
 \renewcommand{\arraystretch}{1.0}
 \begin{tabularx}{\columnwidth}{@{}>{\raggedright\arraybackslash}X@{\hspace{1pt}}ccc@{\hspace{0pt}}r@{\hspace{6pt}}cr@{}}
 \toprule
 \multicolumn{3}{c}{\textbf{Generator}} & \multicolumn{2}{c}{\textbf{Sampling}} & \multicolumn{2}{c}{\textbf{Quality}} \\
 \cmidrule(lr){1-3}\cmidrule(lr){4-5}\cmidrule(lr){6-7}
 \textbf{Method} & \textbf{Net.} & \mbox{\textbf{Param(M)}} & \textbf{$T$} & \mbox{\textbf{NFE(SP)}} & \textbf{IS}$\uparrow$ & \textbf{FID}$\downarrow$ \\
 \midrule
 \multicolumn{7}{c}{\textit{LSUN Bedroom}} \\
 \sddatasetline
 \mbox{DDPM \cite{ho2020ddpm}} & ANN & 64.47 & / & 1000\,(\sdcross) & -- & 29.48 \\
 \cmidrule(lr){1-7}
 \mbox{SDDPM \cite{cao2024sdm}} & SNN & 63.61 & 4 & 1000\,(\sdcross) & -- & 47.64 \\
 \mbox{SD + ALS \cite{feng2025lateral}} & SNN & -- & 2 & 1000\,(\sdcross) & -- & 29.77 \\
 \cmidrule(lr){1-7}
 \rowcolor{statementfill}
 \mbox{\sdemph{Spike-Drift}} & SNN & \sdemph{5.93} & 4 & \sdemph{1}\,(\sdcheck) & -- & \sdemph{12.52} \\
 \midrule
 \multicolumn{7}{c}{\textit{CelebA}} \\
 \sddatasetline
 \mbox{VAE \cite{kingma2013vae}} & ANN & 3.76 & / & 1\,(\sdcheck) & 3.231 & 92.53 \\
 \mbox{Hybrid GAN \cite{rosenfeld2022hybridgan}} & Hybrid & -- & 16 & 1\,(\sdcheck) & -- & 63.18 \\
 \mbox{DDPM \cite{ho2020ddpm}} & ANN & 64.47 & / & 1000\,(\sdcross) & -- & 20.34 \\
 \cmidrule(lr){1-7}
 \mbox{FSVAE \cite{kamata2022fsvae}} & SNN & 6.37 & 16 & 1\,(\sdcheck) & 3.697 & 101.6 \\
 \mbox{SGAD \cite{feng2024sgad}} & SNN & -- & 16 & 1\,(\sdcheck) & -- & 151.3 \\
 \mbox{FSDDIM \cite{watanabe2023fsddim}} & SNN & -- & 4 & 1000\,(\sdcross) & -- & 36.08 \\
 \mbox{SDDPM \cite{cao2024sdm}} & SNN & 63.61 & 4 & 1000\,(\sdcross) & -- & 25.09 \\
 \mbox{SD + ALS \cite{feng2025lateral}} & SNN & -- & 2 & 1000\,(\sdcross) & -- & 19.35 \\
 \cmidrule(lr){1-7}
 \rowcolor{statementfill}
 \mbox{\sdemph{Spike-Drift}} & SNN & \sdemph{5.93} & 4 & \sdemph{1}\,(\sdcheck) & -- & \sdemph{14.81} \\
 \midrule
 \multicolumn{7}{c}{\textit{CIFAR-10}} \\
 \sddatasetline
 \mbox{VAE \cite{kingma2013vae}} & ANN & 1.13 & / & 1\,(\sdcheck) & 2.591 & 229.6 \\
 \mbox{Hybrid GAN \cite{rosenfeld2022hybridgan}} & Hybrid & -- & 16 & 1\,(\sdcheck) & -- & 72.64 \\
 \mbox{DDIM \cite{song2021ddim}} & ANN & 64.47 & / & 200\,(\sdcross) & 8.428 & 18.49 \\
 \mbox{DDPM \cite{ho2020ddpm}} & ANN & 64.47 & / & 1000\,(\sdcross) & 8.380 & 19.04 \\
 \mbox{DDIM$_{\rm ema}$ \cite{song2021ddim}} & ANN & 64.47 & / & --\,(\sdcross) & 8.902 & 12.13 \\
 \mbox{DDPM$_{\rm ema}$ \cite{ho2020ddpm}} & ANN & 64.47 & / & 1000\,(\sdcross) & 8.846 & 13.38 \\
 \cmidrule(lr){1-7}
 \mbox{FSVAE \cite{kamata2022fsvae}} & SNN & 3.87 & 16 & 1\,(\sdcheck) & 2.945 & 175.5 \\
 \mbox{SGAD \cite{feng2024sgad}} & SNN & -- & 16 & 1\,(\sdcheck) & -- & 181.5 \\
 \mbox{Spiking-Diff. \cite{liu2023spikingdiffusion}} & SNN & -- & 16 & --\,(\sdcross) & -- & 120.5 \\
 \mbox{FSDDIM \cite{watanabe2023fsddim}} & SNN & -- & 4 & 1000\,(\sdcross) & -- & 51.46 \\
 \mbox{FSDDIM \cite{watanabe2023fsddim}} & SNN & -- & 8 & 1000\,(\sdcross) & -- & 46.14 \\
 \mbox{SDDPM \cite{cao2024sdm}} & SNN & 63.61 & 4 & 1000\,(\sdcross) & 7.440 & 19.73 \\
 \mbox{SDDPM \cite{cao2024sdm}} & SNN & 63.61 & 8 & 1000\,(\sdcross) & 7.584 & 17.27 \\
 \mbox{SDDPM$^{\dagger}$ \cite{cao2024sdm}} & SNN & 63.61\textsuperscript{\textdagger} & 4 & 1000\,(\sdcross) & 7.654 & 18.57 \\
 \mbox{SDDPM$^{\dagger}$ \cite{cao2024sdm}} & SNN & 63.61\textsuperscript{\textdagger} & 8 & 1000\,(\sdcross) & 7.814 & 15.45 \\
 \mbox{SDDIM$^{\dagger}$ \cite{cao2024sdm}} & SNN & 63.61\textsuperscript{\textdagger} & 8 & 50\,(\sdcross) & 7.834 & 16.02 \\
 \mbox{SDPM-Solver$^{\dagger}$ \cite{cao2024sdm}} & SNN & 63.61\textsuperscript{\textdagger} & 8 & 20\,(\sdcross) & 7.180 & 30.85 \\
 \mbox{A-SDPM$^{\dagger}$ \cite{cao2024sdm}} & SNN & 63.61\textsuperscript{\textdagger} & 8 & 500\,(\sdcross) & 7.844 & 12.95 \\
 \mbox{SD + ALS \cite{feng2025lateral}} & SNN & -- & 4 & 1000\,(\sdcross) & -- & 12.81 \\
 \cmidrule(lr){1-7}
 \rowcolor{statementfill}
 \mbox{\sdemph{Spike-Drift}} & SNN & \sdemph{5.74} & 4 & \sdemph{1}\,(\sdcheck) & \sdemph{8.587} & \sdemph{12.47} \\
 \bottomrule
 \end{tabularx}
 \par\smallskip
 \begin{minipage}{\columnwidth}
 \footnotesize
 A-SDPM: Analytic-SDPM. $\dagger$: TSM adds $2\!\times\!10^{-4}$M parameters.
 \end{minipage}
 \vspace{-0.8cm}
\end{table}

%% file: sec/ablation_results.tex
\setcounter{topnumber}{1}
\begin{figure}[t]
\centering
 \includegraphics[width=\columnwidth]{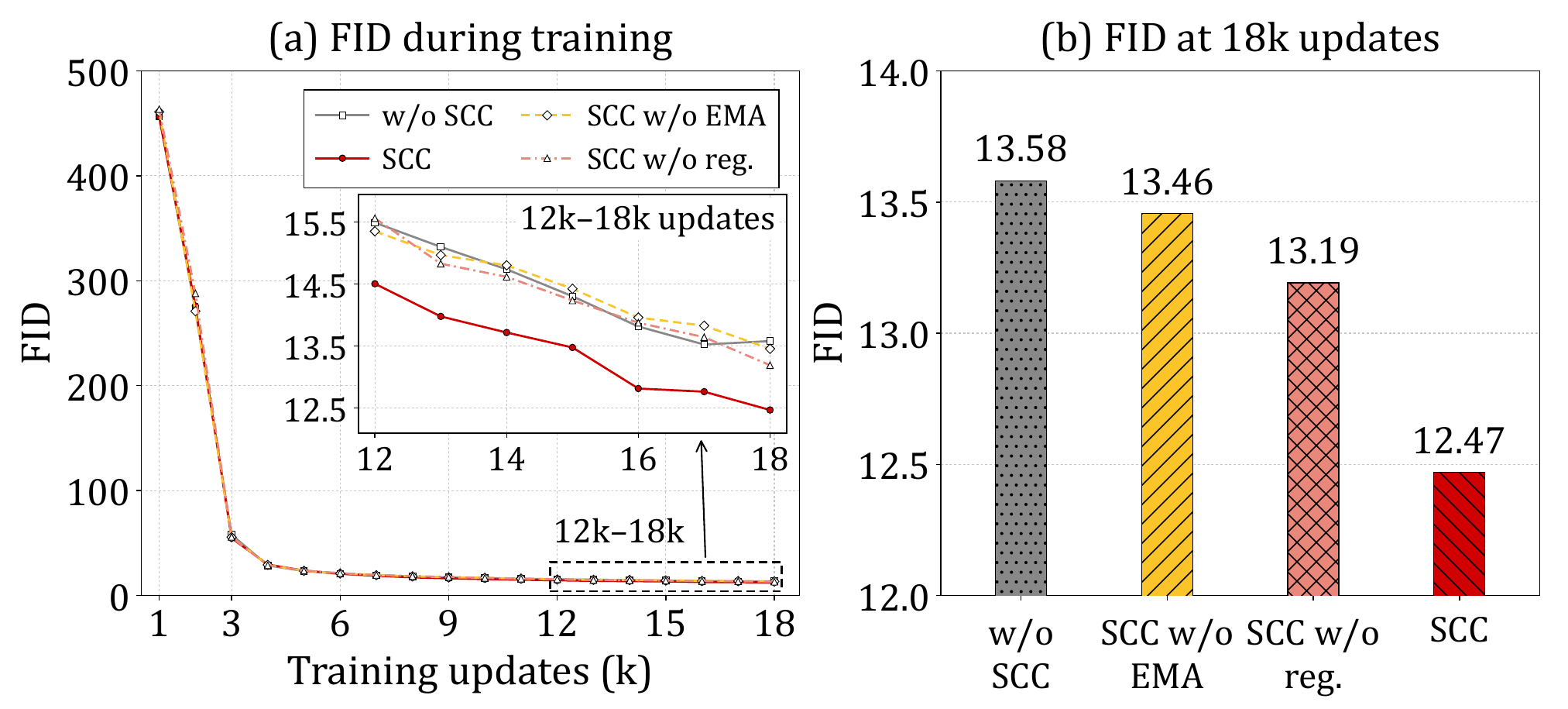}
\caption{\textbf{Ablation studies of SCC on CIFAR-10.} (a) FID during training, with the inset highlighting 12k-18k updates. (b) FID at the final checkpoint after 18k updates. Lower is better.}
 \label{fig:calibration-ablation}
\end{figure}

\paragraph{Ablations of SCC and its key designs.} We first compare four configurations to evaluate the contribution of SCC and its key designs to generation quality: without SCC, full SCC, \textit{SCC w/o EMA} (arithmetic averaging in place of the EMA of calibration statistics), and \textit{SCC w/o reg.} (without regularization toward $\mathbf I$). The latter two variants are based on full SCC. All configurations use the same generator and are trained for 18k updates. As shown in Figure~\ref{fig:calibration-ablation}(a), full SCC achieves the lowest FID at every evaluation from 12k to 18k updates. Figure~\ref{fig:calibration-ablation}(b) further compares the final checkpoints: full SCC reduces FID from $13.58$ without SCC to $12.47$, an $8.2\%$ reduction. Replacing the EMA of calibration statistics with arithmetic averaging increases FID to $13.46$, while removing regularization increases it to $13.19$. These results show that SCC improves generation quality, with contributions from both the EMA of calibration statistics and regularization.

%% file: sec/calibration_response_results.tex
\begin{figure}[t]
\centering
 \includegraphics[width=\columnwidth]{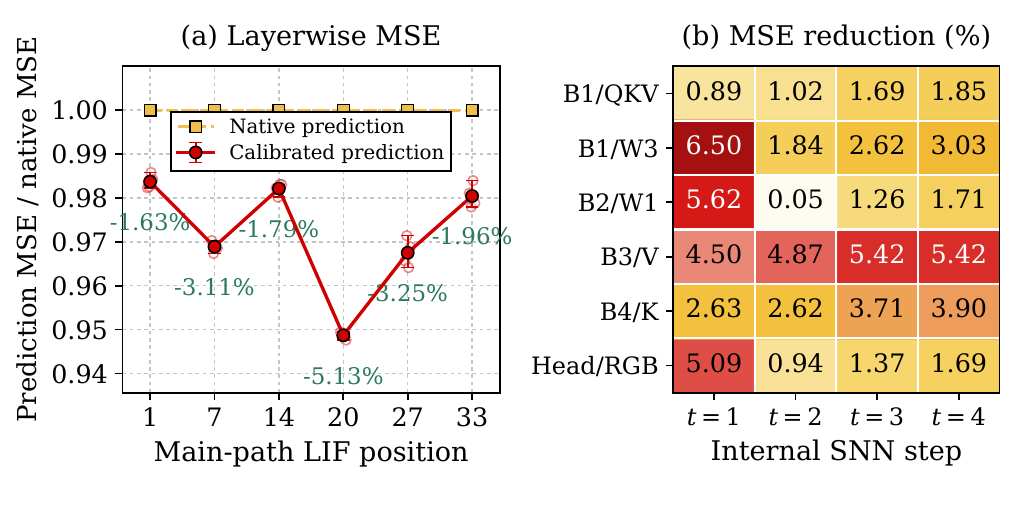}
 \caption{\textbf{Effect of SCC on spike change prediction.} (a) Prediction MSE normalized by the original prediction MSE; error bars show the range across four input groups. (b) Mean relative MSE reduction across layers and internal time steps. Both panels use the same actual optimizer update.}
 \label{fig:calibration-response}
\end{figure}

\paragraph{Effect of calibration on spike change prediction accuracy.} We then compare the original and calibrated prediction errors to assess whether the correction matrix improves local spike change prediction accuracy. Using fixed inputs and the same actual parameter update, we record the observed spike change $\Delta\mathbf s_i=\mathbf s_i^+-\mathbf s_i^-$ and compute the mean squared error (MSE) of the original prediction $\widehat{\Delta\mathbf s}_i$ and the calibrated prediction $\mathbf C\widehat{\Delta\mathbf s}_i$, each against $\Delta\mathbf s_i$. A lower MSE indicates closer agreement between the prediction and the observed spike change. As shown in Figure~\ref{fig:calibration-response}(a), calibration reduces prediction MSE in all six selected layers, with a mean relative reduction of $2.81\%$ compared with the original prediction. Figure~\ref{fig:calibration-response}(b) further evaluates MSE at each internal time step. All 24 layer--time step combinations show positive mean relative reductions, ranging from $0.05\%$ to $6.50\%$. These results show that predictions calibrated by $\mathbf C$ agree more closely with observed spike changes, with gains varying across network layers and internal time steps.

%% file: sec/energy_results.tex
\begin{table}[!t]
 \centering
 \caption{\textbf{Generation quality and energy consumption on CIFAR-10.} Energy is per generated image and includes internal time steps and NFE. Energy reduction is $E_{\rm baseline}/E_{\rm ours}$ ($1\times$ for ours).}
 \label{tab:inference-energy}
 \small
 \setlength{\tabcolsep}{1.8pt}
 \begin{tabularx}{\columnwidth}{@{}lcc *{2}{>{\centering\arraybackslash}X} cc@{}}
 \toprule
 Model & $T$ & NFE & IS$\uparrow$ & FID$\downarrow$ & $E_{\rm image}$ (mJ) & Energy reduction \\
 \midrule
 SDDPM$^\dagger$ & 4 & 1000 & 7.654 & 18.57 & 10,970 & $10{,}580\times$ \\
 SDDPM$^\dagger$ & 8 & 1000 & 7.814 & 15.45 & 22,960 & $22{,}144\times$ \\
 \rowcolor{statementfill}
 Spike-Drift & 4 & 1 & \textbf{8.587} & \textbf{12.47} & \textbf{1.037} & $\mathbf{1.00}\times$ \\
 \bottomrule
 \end{tabularx}
\end{table}

\section{Conclusion}

Spiking neural networks offer a promising approach to efficient image generation. This paper presents Spike-Drift, which combines a DiT-based spiking generator with a feature-space drifting objective to generate images in a single forward pass. To address the update prediction mismatch observed in the baseline, SCC calibrates predicted spike changes against observed changes and adjusts subsequent gradients. Experiments on CIFAR-10, CelebA, and LSUN Bedroom demonstrate competitive generation quality with compact generators. Ablation studies support the effectiveness of SCC, and energy analysis indicates lower theoretical inference energy. These results highlight the potential of spike-driven drifting models for efficient image generation.

%% file: sec/appendix_proofs.tex
\section{First-order analysis and SCC}
\label{app:proofs}
We prove the first-order results for feature and spike prediction in Secs.~\ref{sec:challenge} and~\ref{sec:octc}. We then derive the online solution for the correction matrix and outline SCC training.

\subsection{Proof of Theorem~\ref{thm:first-order-response} }
\label{app:first-order-proof}
\begin{proof}
We keep the noise, conditioning inputs, feature scales, and pre-update drifting target fixed, as in Sec.~\ref{sec:challenge}. With a locally Lipschitz Jacobian, Taylor expansion at $\theta$ gives
\begin{equation}
\mathbf f_{\theta+\eta\Delta\theta}-\mathbf f_\theta
=\eta\mathbf J_\theta\Delta\theta
+O\!\left(\eta^2\|\Delta\theta\|_2^2\right).
\end{equation}
Since $\Delta\theta$ is fixed, the remainder is $O(\eta^2)$ as $\eta\to0^+$, giving Eq.~\eqref{eq:taylor-response}. Expanding the squared distance in Eq.~\eqref{eq:target-error} gives
\begin{equation}
\Delta\mathrm E(\eta)
=\frac{-2\langle\mathbf V,\mathbf R_\eta\rangle+\|\mathbf R_\eta\|_2^2}
{\|\mathbf V\|_2^2}.
\end{equation}
By Eq.~\eqref{eq:taylor-response}, the inner-product term is
$-2\eta\langle\mathbf V,\mathbf J_\theta\Delta\theta\rangle/\|\mathbf V\|_2^2+O(\eta^2)$.
Since $\mathbf R_\eta=O(\eta)$ and $\mathbf V\neq0$ is fixed, the squared-displacement term is $O(\eta^2)$, giving Eq.~\eqref{eq:taylor-target-error}.
\end{proof}
For the hard-spike generator, Sec.~\ref{sec:challenge} uses the surrogate Jacobian $\widetilde{\mathbf J}_\theta$ in Eq.~\eqref{eq:predicted-target-error} and compares the prediction with the measured change.

\subsection{Proof of Proposition~\ref{prop:native-response} }
\label{app:native-response-proof}
\begin{proof}
We fix the parameters, thresholds, initial state, and backward rule of a recorded computation of neuron $i$. Let $\mathbf h_i$ record the membrane potentials before firing ($\mathbf h^\ell[t]$ in Sec.~\ref{sec:lif}) and let $\mathbf u\in\mathbb R^T$ be the variable input current sequence. With firing threshold $\vartheta$ (position dependent for PE-LIF) and an antiderivative $\phi$ of the surrogate spike derivative, we replace the hard spike function at step $t$ by
\begin{equation}
q_{i,t}(\xi)=\mathbf s_i[t]+\phi(\xi-\vartheta)
-\phi(\mathbf h_i[t]-\vartheta).
\label{eq:anchored-spike-surrogate}
\end{equation}
At the recorded potential, $q_{i,t}(\mathbf h_i[t])=\mathbf s_i[t]$ and $q_{i,t}'(\mathbf h_i[t])=\phi'(\mathbf h_i[t]-\vartheta)$ match the recorded spike and the surrogate derivative used in backpropagation. For the derivative in Appendix~\ref{sec:experimental-setup}, we can take $\phi(\xi)=\xi/(1+2|\xi|)$.

We retain the membrane integration and reset in Sec.~\ref{sec:lif} and hold the input to each stopped gradient edge at its recorded value. Unrolling for $T$ steps gives the soft spike mapping $\widetilde{\operatorname{LIF}}_i(\mathbf u)$. At $\mathbf u=\mathbf i_i$, each replacement matches its recorded value, so induction over time gives $\widetilde{\operatorname{LIF}}_i(\mathbf i_i)=\mathbf s_i$. At this input, the spike functions have their surrogate derivatives, the stopped edges contribute zero derivative, and the other operations retain their derivatives. The chain rule gives
\begin{equation}
\left.\frac{\partial\widetilde{\operatorname{LIF}}_i(\mathbf u)}{\partial\mathbf u}\right|_{\mathbf u=\mathbf i_i}
=\widetilde{\mathbf J}_i.
\label{eq:proxy-jacobian}
\end{equation}
The transpose reproduces the original backward map $\partial\mathcal L/\partial\mathbf s_i\mapsto\widetilde{\mathbf J}_i^\top(\partial\mathcal L/\partial\mathbf s_i)$. Since output $t$ depends only on currents at steps $1,\ldots,t$, $\widetilde{\mathbf J}_i$ is lower triangular.

The surrogate spike derivatives are locally Lipschitz and the remaining neuron operations are affine, so the unrolled Jacobian is locally Lipschitz. Let $L_{\mathrm{loc}}$ be its Lipschitz constant in a neighborhood of $\mathbf i_i$ containing the perturbation segment. The Taylor remainder is
\begin{equation}
\begin{aligned}
\boldsymbol\epsilon_i
&=\widetilde{\operatorname{LIF}}_i(\mathbf i_i+\delta\mathbf i_i)
-\mathbf s_i-\widetilde{\mathbf J}_i\delta\mathbf i_i\\
&=\int_0^1\!\left[D\widetilde{\operatorname{LIF}}_i(\mathbf i_i+a\delta\mathbf i_i)
-\widetilde{\mathbf J}_i\right]\delta\mathbf i_i\,da,
\end{aligned}
\end{equation}
where $D\widetilde{\operatorname{LIF}}_i$ denotes the Jacobian. It follows that
\begin{equation}
\|\boldsymbol\epsilon_i\|_2
\leq\int_0^1 L_{\mathrm{loc}}a\|\delta\mathbf i_i\|_2^2\,da
=\frac{L_{\mathrm{loc}}}{2}\|\delta\mathbf i_i\|_2^2.
\end{equation}
Together, the expansion and bound give Eq.~\eqref{eq:native-jacobian}.
\end{proof}
The linear term gives the uncalibrated prediction $\widehat{\delta\mathbf s}_i=\widetilde{\mathbf J}_i\delta\mathbf i_i$. For a measured update, SCC uses $\widehat{\Delta\mathbf s}_i=\widetilde{\mathbf J}_i^-\Delta\mathbf i_i$ in Eq.~\eqref{eq:calibrated-spike-output} and fits $\mathbf C$ to align the calibrated prediction with the observed hard spike change $\Delta\mathbf s_i$.

\subsection{Constrained calibration and online solution}
\label{app:calibration-solve}
We solve the objective in Sec.~\ref{sec:octc} for one spiking layer and omit its index. The neurons share $\mathbf C$, and $i$ indexes those used for calibration.

\paragraph{Least-squares statistics.}
At iteration $k$, the objective in Eq.~\eqref{eq:basic-calibration} can be written using $\mathbf A_k$ and $\mathbf B_k$ from Eq.~\eqref{eq:calibration-moments} as
\begin{equation}
\operatorname{tr}(\mathbf C\mathbf A_k\mathbf C^\top)
-2\operatorname{tr}(\mathbf C\mathbf B_k^\top)+\mathrm{const},
\end{equation}
where the constant is independent of $\mathbf C$. Setting the derivative $2(\mathbf C\mathbf A_k-\mathbf B_k)$ to zero gives $\mathbf C_{\mathrm{LS}}\mathbf A_k=\mathbf B_k$. For invertible $\mathbf A_k$, $\mathbf C_{\mathrm{LS}}=\mathbf B_k\mathbf A_k^{-1}$. For singular $\mathbf A_k$, the unregularized minimizer can be nonunique. The ridge term below gives a unique solution for each row.

\paragraph{Combining recent observations.}
We pool observations across workers to form the layer statistics and combine them across iterations using Eq.~\eqref{eq:ema-moments}. The correction for zero initialization is
\begin{equation}
\widehat{\mathbf A}_k=\frac{\bar{\mathbf A}_k}{1-\rho^k},\qquad
\widehat{\mathbf B}_k=\frac{\bar{\mathbf B}_k}{1-\rho^k}.
\label{eq:corrected-moments}
\end{equation}
For $0<\rho<1$ and $k\geq1$, these matrices are weighted averages of the past statistics:
\begin{equation}
\begin{aligned}
\widehat{\mathbf A}_k&=\sum_{m=1}^k w_{k,m}\mathbf A_m,\quad
\widehat{\mathbf B}_k=\sum_{m=1}^k w_{k,m}\mathbf B_m,\\
w_{k,m}&=\frac{(1-\rho)\rho^{k-m}}{1-\rho^k},\quad
\sum_{m=1}^k w_{k,m}=1.
\end{aligned}
\end{equation}
The fit uses an exponentially weighted average of calibration objectives through iteration $k$. For $\rho=0$, only the current iteration contributes. This EMA is separate from the generator parameter EMA for inference.

\paragraph{Causal fitting with regularization.}
We use the corrected statistics to fit a lower-triangular matrix and penalize its deviation from the identity matrix $\mathbf I$:
\begin{equation}
\begin{aligned}
\widetilde{\mathbf C}_k
&=\underset{\mathbf C\;\text{lower triangular}}{\arg\min}\\
&\quad\big[\operatorname{tr}(\mathbf C\widehat{\mathbf A}_k\mathbf C^\top)
-2\operatorname{tr}(\mathbf C\widehat{\mathbf B}_k^\top)\\
&\qquad+\lambda_k\|\mathbf C-\mathbf I\|_F^2\big],
\end{aligned}
\label{eq:ridge}
\end{equation}
Here $\|\cdot\|_F$ is the Frobenius norm. The trace terms give the weighted calibration loss up to a constant. To limit departures from the original prediction in directions with little observed variation, we use
\begin{equation}
\lambda_k=\lambda_{\mathrm{rel}}\frac{\operatorname{tr}(\widehat{\mathbf A}_k)}{T}
+\epsilon_{\mathrm{ridge}},
\end{equation}
where $\lambda_{\mathrm{rel}}\geq0$ sets the relative penalty and $\epsilon_{\mathrm{ridge}}>0$ ensures $\lambda_k>0$. The objective separates across rows. For row $t$, setting the derivative on $\mathcal I_t=\{1,\ldots,t\}$ to zero gives
\begin{equation}
\begin{aligned}
(\widetilde{\mathbf C}_k)_{t,\mathcal I_t}
={}&\big[(\widehat{\mathbf B}_k)_{t,\mathcal I_t}+\lambda_k\mathbf e_t^\top\big]\\
&\cdot\big[(\widehat{\mathbf A}_k)_{\mathcal I_t,\mathcal I_t}+\lambda_k\mathbf I_t\big]^{-1},
\end{aligned}
\label{eq:row-solve}
\end{equation}
Here $\mathbf e_t$ is the last coordinate vector in $\mathbb R^t$ and $\mathbf I_t$ is the $t\times t$ identity. Since $\widehat{\mathbf A}_k$ is positive semidefinite and $\lambda_k>0$, every row system is positive definite. The product of the lower-triangular matrices $\mathbf C$ and $\widetilde{\mathbf J}_i$ preserves the dependence of spike output $t$ on currents through step $t$.

\paragraph{Bounding the correction.}
We shrink the fit toward $\mathbf I$:
\begin{equation}
\begin{aligned}
\mathbf C_k=\mathbf I+{}&\min\!\left(1,\frac{r}{\|\widetilde{\mathbf C}_k-\mathbf I\|_2}\right)\\
&\cdot(\widetilde{\mathbf C}_k-\mathbf I),\qquad0\leq r<1.
\end{aligned}
\label{eq:bound}
\end{equation}
We use the spectral norm and set $\mathbf C_k=\mathbf I$ if $\widetilde{\mathbf C}_k=\mathbf I$. Shrinking the solution of Eq.~\eqref{eq:ridge} preserves its lower-triangular structure and gives $\|\mathbf C_k-\mathbf I\|_2\leq r$. For a fixed incoming spike gradient and neuron computation, the modulation in Eq.~\eqref{eq:corrected-vjp} and the local backward operator satisfy
\begin{gather}
\left\|(\mathbf C_k^\top-\mathbf I)\frac{\partial\mathcal L}{\partial\mathbf s_i}\right\|_2
\leq r\left\|\frac{\partial\mathcal L}{\partial\mathbf s_i}\right\|_2,\\
\|\widetilde{\mathbf J}_i^\top\mathbf C_k^\top-\widetilde{\mathbf J}_i^\top\|_2
\leq r\|\widetilde{\mathbf J}_i\|_2.
\end{gather}
The input current gradient thus changes by at most $r\|\widetilde{\mathbf J}_i\|_2\|\frac{\partial\mathcal L}{\partial\mathbf s_i}\|_2$ for the same incoming gradient.

\subsection{Training procedure with SCC}
\label{app:training-procedure}

In Algorithm~\ref{alg:octc}, both forward passes use the same noise and conditioning inputs and produce binary spikes. The second pass runs without gradients. We use the paired currents and spikes to fit $\mathbf C_k$ for the next backward pass independently of the generator optimizer.

\begin{algorithm}[H]
\caption{Spike-Drift training with SCC}
\label{alg:octc}
\begin{algorithmic}[1]
\State Initialize $\theta$ and its inference EMA
\State In each spiking layer, set $\mathbf C_0=\mathbf I$ and $\bar{\mathbf A}_0=\bar{\mathbf B}_0=\mathbf0$
\For{$k=1,\ldots,K$}
 \State Sample $\mathbf z,c$ and real data
 \State Run $G_\theta(\mathbf z,c)$; compute $\mathcal L$ and record $\mathbf i_i^-,\mathbf s_i^-,\widetilde{\mathbf J}_i^-$
 \State Backpropagate with fixed $\mathbf C_{k-1}$ (Eq.~\eqref{eq:corrected-vjp})
 \State Clip gradients; update $\theta$ (AdamW) and its EMA
 \State Rerun $G_\theta(\mathbf z,c)$ without gradients; record $\mathbf i_i^+,\mathbf s_i^+$
 \For{each spiking layer}
  \State Compute $\Delta\mathbf i_i,\Delta\mathbf s_i$; predict $\widehat{\Delta\mathbf s}_i$ (Eq.~\eqref{eq:calibrated-spike-output})
  \State Update statistics using Eqs.~\eqref{eq:calibration-moments} and~\eqref{eq:ema-moments}
  \State Fit and bound $\mathbf C_k$ using $\frac{\bar{\mathbf A}_k}{(1-\rho^k)},\frac{\bar{\mathbf B}_k}{(1-\rho^k)}$
 \EndFor
\EndFor
\State \Return the generator with inference EMA weights
\end{algorithmic}
\end{algorithm}

%% file: sec/appendix_experimental_setup.tex
\section{Training and evaluation protocols}
\label{sec:experimental-setup}

\subsection{Datasets and preprocessing}
We use CIFAR-10 for class-conditional generation at $32\!\times\!32$ and CelebA and LSUN Bedroom for unconditional generation at $64\!\times\!64$. CIFAR-10 provides 50k training images. For CelebA, we use the official training split of 162,770 images, take a $148\!\times\!148$ center crop of each image, and resize the crop to $64\!\times\!64$ by bilinear interpolation.

\subsection{Training and evaluation settings}
\label{app:nfe-accounting}

\paragraph{Generator configuration.}
The CIFAR-10 generator in Sec.~\ref{sec:baseline} uses four spiking DiT blocks of width 256, four attention heads, $2\!\times\!2$ patches, and 16 condition tokens. The $64\!\times\!64$ generators retain the backbone and use one fixed class index. All use $T=4$ internal steps. Excluding frozen encoders and training-only calibration state, the inference generators have 5,737,740 trainable parameters on CIFAR-10 and 5,932,044 at $64\!\times\!64$.

\paragraph{Spiking neuron settings.}
For CIFAR-10, we use time constant $\tau_m=2$ and the soft reset in Sec.~\ref{sec:lif}. The surrogate spike derivative is $\phi'(u)=(1+2|u|)^{-2}$, where $u$ is the pre-firing membrane potential relative to threshold. It defines the current-to-spike surrogate Jacobian $\widetilde{\mathbf J}_i$ in Sec.~\ref{sec:octc} before applying $\mathbf C$. The base firing threshold is $\vartheta_0=1$, the PE-LIF amplitude is $a_{\rm PE}=0.25$, and the attention output-projection gate threshold is $0.5$.

\paragraph{Training and calibration.}
On CIFAR-10, two frozen pretrained encoders and pixel representations yield $J=99$ equally weighted feature groups in Eq.~\eqref{eq:feature-drift-loss}, with drifting kernel temperatures $\{0.02,0.05,0.2\}$. We initialize the generators randomly. The main CIFAR-10 comparison uses the full SCC model after 18k updates with 1024 generated inputs per update. We train on CelebA and LSUN Bedroom for 16k updates each.

On CIFAR-10, SCC uses $\rho=0.95$ for the calibration-statistics EMA, relative ridge coefficient $\lambda_{\mathrm{rel}}=0.01$, stabilizer $\epsilon_{\mathrm{ridge}}=10^{-12}$, and correction radius $r=0.75$. It samples up to 4096 neuron trajectories per spiking layer per generator call. On CelebA, SCC samples 1024 per generator call and pools 65,536 per spiking layer per optimizer update. We record currents and spikes across all $T$ steps before and after the update to form the statistics in Sec.~\ref{sec:octc}. The 40 CIFAR-10 spiking layers each use a correction matrix $\mathbf C$. At $T=4$, each lower triangle contributes ten coefficients, for 400 in total. Appendix~\ref{app:calibration-solve} details the fit and bounds.

\paragraph{Sampling cost.}
NFE counts complete generator or denoiser evaluations, and $T$ counts internal SNN steps per evaluation. In Table~\ref{tab:generation-comparison}, we report literature results under their original evaluation protocols and use the reported or released sampling configurations for NFE where available.

\subsection{Generation results and training evolution}
Table~\ref{tab:generation-comparison} reports FIDs of $14.81$ on CelebA and $12.52$ on LSUN Bedroom. Figure~\ref{fig:training-evolution} follows four selected noise--style pairs from one CelebA run at 0.5k, 2k, 5k, 7.5k, 10k, 12.5k, and 16k updates. Rows hold Gaussian noise, discrete style codes, and class index fixed, while each column uses one checkpoint. Facial identity can vary across checkpoints with fixed inputs.
We generate each image independently in evaluation mode with saved generator parameter EMA weights, CFG scale~1, $T=4$, and $\mathrm{NFE}=1$, resetting neuron states between forwards.

\subsection{SCC ablations on CIFAR-10}
\label{app:calibration-ablation}

Figure~\ref{fig:calibration-ablation} compares the four variants at the same cumulative budget of 18k updates. They share the generator architecture, Shiftmax, PE-LIF, the feature-space drifting objective, AdamW settings, and an effective batch of 1024 generated inputs per update. We evaluate all configurations with the same CIFAR-10 FID protocol, using the generator parameter EMA with decay $0.999$ and CFG scale~2.

The baseline uses the original surrogate gradient ($\mathbf C=\mathbf I$). \textit{SCC w/o EMA} weights the updates equally when averaging calibration statistics and keeps $\lambda_{\mathrm{rel}}=0.01$. \textit{SCC w/o reg.} removes the relative penalty toward $\mathbf I$ by setting $\lambda_{\mathrm{rel}}=0$, with $\rho=0.95$ for the calibration-statistics EMA and $\epsilon_{\mathrm{ridge}}=10^{-12}$ for numerical stability. Both variants retain the lower-triangular structure and correction radius $r=0.75$.

\subsection{Feature and spike prediction diagnostics}
\label{app:calibration-response-protocol}

\paragraph{Layerwise feature response.}
For Fig.~\ref{fig:response}, we load training weights and AdamW states from the ANN and SNN checkpoints respectively. Both models share sampled inputs, real samples, the feature estimator, and the feature-group metric. Before each intervention, we restore parameters and optimizer state, compute a full AdamW increment with the saved moments and original global gradient clipping, and apply only the selected Transformer block's increment ($\eta=1$). All four blocks use the same fixed inputs, feature scales $\sigma_j$, and pre-update target $\mathbf f_\theta+\mathbf V$ (Sec.~\ref{sec:challenge}). We compare Eq.~\eqref{eq:predicted-target-error} with Eq.~\eqref{eq:target-error}. Shading spans four held-out input groups covering two class pairs.

\paragraph{Local spike prediction.}
For Fig.~\ref{fig:calibration-response}, we use $T=4$, CFG scale~2, $r=0.5$, and $\eta=1$. Four held-out groups cover two class pairs, with 32 generated samples per class. We apply one full SCC-calibrated AdamW update with the saved moments, learning rate, and global gradient clipping. We compare the original prediction $\widehat{\Delta\mathbf s}_i=\widetilde{\mathbf J}_i^-\Delta\mathbf i_i$ and the calibrated prediction $\mathbf C\widehat{\Delta\mathbf s}_i$ from Eq.~\eqref{eq:calibrated-spike-output} against the same recorded $\Delta\mathbf s_i$, with $\mathbf C$ fixed on the held-out data.

For layer $\ell$ with $N_{\mathrm{cal}}$ recorded neuron trajectories indexed by $i$, its local prediction error is
\begin{equation}
 \mathcal E_\ell(\mathbf P)=\frac{1}{N_{\mathrm{cal}}T}\sum_{i=1}^{N_{\mathrm{cal}}}
 \left\|\Delta\mathbf s_{\ell,i}-\mathbf P\widetilde{\mathbf J}_{\ell,i}^-\Delta\mathbf i_{\ell,i}\right\|_2^2,
 \label{eq:local-prediction-mse}
\end{equation}
where $\mathbf P=\mathbf I$ for the native prediction and $\mathbf P=\mathbf C_\ell$ for the calibrated prediction. The feature-level metric above is the target-error change $\Delta\mathrm E(\eta)$ in Eq.~\eqref{eq:target-error}.

Before evaluating errors, we select positions 1, 7, 14, 20, 27, and 33 uniformly along the 33 main-path spiking layers. They correspond to block 1 QKV input, block 1 SwiGLU W3 input, block 2 SwiGLU W1 input, block 3 value spikes, block 4 key spikes, and the RGB-head input. The selection excludes conditioning branches and LIF neurons on fixed noise patches.

For Fig.~\ref{fig:calibration-response}(a), we compute Eq.~\eqref{eq:local-prediction-mse} for both predictions on the same trajectories. For each layer and input group, we average over neurons and all $T$ steps, then form the calibrated-to-original MSE ratio. We average the four paired ratios, with error bars spanning their range. For Fig.~\ref{fig:calibration-response}(b), we average squared errors over neurons at each step $t$ and compute $100(1-\mathrm{MSE}_{\mathbf C,t}/\mathrm{MSE}_{\mathbf I,t})$ per group. Each heatmap cell averages the four paired reductions.

\paragraph{Local prediction results.}
In Fig.~\ref{fig:calibration-response}(a), SCC reduces MSE in all 24 layer--input combinations. The mean paired reductions at the six layers are $1.63\%$, $3.11\%$, $1.79\%$, $5.13\%$, $3.25\%$, and $1.96\%$, respectively. Their equally weighted mean is $2.81\%$.

All 24 layer--time cells in Fig.~\ref{fig:calibration-response}(b) improve on average. At $t=1$, the block 1 W3 input, block 2 W1 input, and RGB-head input improve by $6.50\%$, $5.62\%$, and $5.09\%$, respectively. From $t=1$ to $t=4$, the reductions rise from $0.89\%$ to $1.85\%$ for block 1 QKV input and from $2.63\%$ to $3.90\%$ for block 4 key spikes. Block 3 value spikes improve by $4.50\%$--$5.42\%$ across the four steps. The mean reduction for block 2 W1 input at $t=2$ is $0.05\%$, with two of four groups improving.

\subsection{Theoretical synaptic energy estimation}
\label{app:energy-protocol}

\paragraph{Synaptic operation counts.}
Following Spikingformer~\cite{zhou2023spikingformer}, we use 45\,nm costs of $e_{\rm MAC}=4.6$\,pJ per multiply--accumulate (MAC) and $e_{\rm AC}=0.9$\,pJ per accumulate (AC). Counts cover all $T$ internal steps. Each term in a dense dot product is one MAC, including continuous-valued matrix products. Spike-driven linear maps count ACs as input spikes times output width, and attention products use key/value spikes times output rows. For spike-driven layer $\ell$ in evaluation $k$, we estimate
\begin{equation}
 A_{\ell,k}=F_\ell\sum_{t=1}^{T}r_{\ell,k,t},
 \label{eq:energy-sop}
\end{equation}
where $F_\ell$ is the dense MAC count per internal step and $r_{\ell,k,t}$ is the input firing rate at step $t$, measured with the trained inference weights.

\paragraph{Energy per generated image.}
Let $M_k$ and $A_k$ be the MAC and AC counts for the $k$th complete network evaluation. We estimate the theoretical synaptic energy per image as
\begin{equation}
 E_{\rm image}=\sum_{k=1}^{\mathrm{NFE}}
 \left(e_{\rm MAC}M_k+e_{\rm AC}A_k\right).
 \label{eq:energy-per-image}
\end{equation}
Each evaluation includes all $T$ internal steps. We sum the MAC and AC costs over the evaluations needed to generate one image.

\paragraph{Spike-Drift evaluation.}
We use the generator parameter EMA weights from the main CIFAR-10 comparison, with $T=4$, CFG scale~2, and one network evaluation per image. We estimate layerwise firing rates on a class-balanced set of 1000 inputs. The estimated counts per image are $5.24\!\times\!10^{5}$ MACs and $1.149\!\times\!10^{9}$ ACs, yielding $1.037$\,mJ by Eq.~\eqref{eq:energy-per-image}.

\paragraph{Comparison with SDDPM.}
We use the estimates in Table~IV of Cao et al.~\cite{cao2024sdm} as the theoretical synaptic costs of one SDDPM denoiser evaluation. Each estimate already includes the internal time steps. Scaling by the 1000 evaluations in DDPM sampling gives $10{,}970$ and $22{,}960$\,mJ per image at $T=4$ and $T=8$, respectively. Table~\ref{tab:inference-energy} reports $E_{\rm baseline}/E_{\rm ours}$ using the unrounded Spike-Drift estimate, giving approximately $10{,}580\times$ and $22{,}144\times$ relative to Spike-Drift ($1\times$).

\subsection{Training budget comparison}
\label{app:training-budget}
Beyond the generation quality and inference energy reported above, Spike-Drift also uses a substantially smaller generator training budget. We continue to use SDDPM~\cite{cao2024sdm}, a representative SNN model with strong image generation performance, as the main comparison.

SDDPM reports a training budget of 500k steps in its Appendix. Spike-Drift uses only 18k generator optimization updates on CIFAR-10 and 16k on each of CelebA and LSUN Bedroom, corresponding to $96.4\%$ and $96.8\%$ fewer updates, respectively. SDDPM's reported update budget is thus approximately $27.8\times$ and $31.3\times$ as large.

Together, these advantages in generation quality, inference energy, and generator training budget make Spike-Drift a competitive baseline for image generation with SNNs.

%% file: main.bbl
\begin{thebibliography}{47}
\providecommand{\natexlab}[1]{#1}
\providecommand{\url}[1]{\texttt{#1}}
\expandafter\ifx\csname urlstyle\endcsname\relax
  \providecommand{\doi}[1]{doi: #1}\else
  \providecommand{\doi}{doi: \begingroup \urlstyle{rm}\Url}\fi

\bibitem[Cao et~al.(2024{\natexlab{a}})Cao, Guo, Wang, Zhou, Cheng, Zhang, and Xu]{cao2024sdm}
Jiahang Cao, Hanzhong Guo, Ziqing Wang, Deming Zhou, Hao Cheng, Qiang Zhang, and Renjing Xu.
\newblock Spiking diffusion models.
\newblock \emph{arXiv preprint arXiv:2408.16467}, 2024{\natexlab{a}}.

\bibitem[Cao et~al.(2024{\natexlab{b}})Cao, Wang, Guo, Cheng, Zhang, and Xu]{cao2024sddpm}
Jiahang Cao, Ziqing Wang, Hanzhong Guo, Hao Cheng, Qiang Zhang, and Renjing Xu.
\newblock Spiking denoising diffusion probabilistic models.
\newblock In \emph{2024 IEEE/CVF Winter Conference on Applications of Computer Vision (WACV)}, pages 4900--4909. IEEE, 2024{\natexlab{b}}.

\bibitem[Davies et~al.(2018)Davies, Srinivasa, Lin, Chinya, Cao, Choday, Dimou, Joshi, Imam, Jain, Liao, Lin, Lines, Liu, Mathaikutty, McCoy, Paul, Tse, Venkataramanan, Weng, Wild, Yang, and Wang]{davies2018loihi}
Mike Davies, Narayan Srinivasa, Tsung-Han Lin, Gautham Chinya, Yongqiang Cao, Sri~Harsha Choday, Georgios Dimou, Prasad Joshi, Nabil Imam, Shweta Jain, Yuyun Liao, Chit-Kwan Lin, Andrew Lines, Ruokun Liu, Deepak Mathaikutty, Steve McCoy, Arnab Paul, Jonathan Tse, Guruguhanathan Venkataramanan, Yi-Hsin Weng, Andreas Wild, Yoonseok Yang, and Hong Wang.
\newblock Loihi: A neuromorphic manycore processor with on-chip learning.
\newblock \emph{IEEE Micro}, 38\penalty0 (1):\penalty0 82--99, 2018.

\bibitem[Deng et~al.(2026)Deng, Li, Li, Du, and He]{deng2026drifting}
Mingyang Deng, He Li, Tianhong Li, Yilun Du, and Kaiming He.
\newblock Generative modeling via drifting.
\newblock \emph{arXiv preprint arXiv:2602.04770}, 2026.

\bibitem[Fang et~al.(2026)Fang, Man, Li, Shi, Fang, and Gu]{fang2026ditconversion}
Haoran Fang, Tianxing Man, Xingchen Li, Wanli Shi, Jinjie Fang, and Bin Gu.
\newblock Trajectory-aware spiking {DiTs} conversion via membrane potential error-feedback.
\newblock In \emph{Proceedings of the 43rd International Conference on Machine Learning}, pages 29284--29297. PMLR, 2026.

\bibitem[Fang et~al.(2023)Fang, Chen, Ding, Yu, Masquelier, Chen, Huang, Zhou, Li, and Tian]{fang2023spikingjelly}
Wei Fang, Yanqi Chen, Jianhao Ding, Zhaofei Yu, Timoth{\'e}e Masquelier, Ding Chen, Liwei Huang, Huihui Zhou, Guoqi Li, and Yonghong Tian.
\newblock {SpikingJelly}: An open-source machine learning infrastructure platform for spike-based intelligence.
\newblock \emph{Science Advances}, 9\penalty0 (40):\penalty0 eadi1480, 2023.

\bibitem[Feng et~al.(2024)Feng, Zhao, and Zeng]{feng2024sgad}
Linghao Feng, Dongcheng Zhao, and Yi Zeng.
\newblock Spiking generative adversarial network with attention scoring decoding.
\newblock \emph{Neural Networks}, 178:\penalty0 106423, 2024.

\bibitem[Feng et~al.(2026)Feng, Zhao, Shen, and Zeng]{feng2025lateral}
Linghao Feng, Dongcheng Zhao, Sicheng Shen, and Yi Zeng.
\newblock Biologically inspired spiking diffusion model with adaptive lateral selection mechanism.
\newblock \emph{Neural Networks}, page 109045, 2026.

\bibitem[Frans et~al.(2025)Frans, Hafner, Levine, and Abbeel]{frans2024shortcut}
Kevin Frans, Danijar Hafner, Sergey Levine, and Pieter Abbeel.
\newblock One step diffusion via shortcut models.
\newblock In \emph{International Conference on Learning Representations}, pages 34668--34684, 2025.

\bibitem[Geng et~al.(2025)Geng, Deng, Bai, Kolter, and He]{geng2025meanflow}
Zhengyang Geng, Mingyang Deng, Xingjian Bai, J.~Zico Kolter, and Kaiming He.
\newblock Mean flows for one-step generative modeling.
\newblock In \emph{Advances in Neural Information Processing Systems}, 2025.

\bibitem[Goodfellow et~al.(2014)Goodfellow, Pouget-Abadie, Mirza, Xu, Warde-Farley, Ozair, Courville, and Bengio]{goodfellow2014gan}
Ian~J. Goodfellow, Jean Pouget-Abadie, Mehdi Mirza, Bing Xu, David Warde-Farley, Sherjil Ozair, Aaron Courville, and Yoshua Bengio.
\newblock Generative adversarial nets.
\newblock In \emph{Advances in Neural Information Processing Systems}, 2014.

\bibitem[Gygax and Zenke(2024)]{gygax2024surrogate}
Julia Gygax and Friedemann Zenke.
\newblock Elucidating the theoretical underpinnings of surrogate gradient learning in spiking neural networks.
\newblock \emph{arXiv preprint arXiv:2404.14964}, 2024.

\bibitem[Ho et~al.(2020)Ho, Jain, and Abbeel]{ho2020ddpm}
Jonathan Ho, Ajay Jain, and Pieter Abbeel.
\newblock Denoising diffusion probabilistic models.
\newblock \emph{Advances in neural information processing systems}, 33:\penalty0 6840--6851, 2020.

\bibitem[Kamata et~al.(2022)Kamata, Mukuta, and Harada]{kamata2022fsvae}
Hiromichi Kamata, Yusuke Mukuta, and Tatsuya Harada.
\newblock Fully spiking variational autoencoder.
\newblock In \emph{Proceedings of the AAAI Conference on Artificial Intelligence}, pages 7059--7067, 2022.

\bibitem[Kingma and Welling(2013)]{kingma2013vae}
Diederik~P. Kingma and Max Welling.
\newblock Auto-encoding variational bayes.
\newblock \emph{arXiv preprint arXiv:1312.6114}, 2013.

\bibitem[Kotariya and Ganguly(2021)]{kotariya2021spikinggan}
Vineet Kotariya and Udayan Ganguly.
\newblock {Spiking-GAN}: A spiking generative adversarial network using time-to-first-spike coding.
\newblock \emph{arXiv preprint arXiv:2106.15420}, 2021.

\bibitem[Li and Wang(2026{\natexlab{a}})]{li2026jeva}
Qi Li and Xinchao Wang.
\newblock Jeva: System one models from first principles.
\newblock \emph{arXiv preprint arXiv:2610.18773}, 2026{\natexlab{a}}.

\bibitem[Li and Wang(2026{\natexlab{b}})]{li2026sponge}
Qi Li and Xinchao Wang.
\newblock Sponge tool attack: Stealthy denial-of-efficiency against tool-augmented agentic reasoning.
\newblock \emph{arXiv preprint arXiv:2601.17566}, 2026{\natexlab{b}}.

\bibitem[Li and Gu(2023)]{li2023vit}
Zhikai Li and Qingyi Gu.
\newblock I-vit: Integer-only quantization for efficient vision transformer inference.
\newblock In \emph{2023 IEEE/CVF International Conference on Computer Vision (ICCV)}, pages 17019--17029. IEEE, 2023.

\bibitem[Liang et~al.(2026)Liang, Zhou, Wei, Wang, Cao, Belatreche, Yang, Zhang, Yang, and Li]{liang2026spikinglm}
Yu Liang, Zijian Zhou, Wenjie Wei, Shuai Wang, Honglin Cao, Ammar Belatreche, Yu Yang, Malu Zhang, Yang Yang, and Haizhou Li.
\newblock {SpikingLM}: Towards fully spiking language model.
\newblock In \emph{Proceedings of the 43rd International Conference on Machine Learning}, pages 73744--73762. PMLR, 2026.

\bibitem[Liu et~al.(2023)Liu, Gan, Wen, Li, Chen, and Chen]{liu2023spikingdiffusion}
Mingxuan Liu, Jie Gan, Rui Wen, Tao Li, Yongli Chen, and Hong Chen.
\newblock Spiking-diffusion: Vector quantized discrete diffusion model with spiking neural networks.
\newblock \emph{arXiv preprint arXiv:2308.10187}, 2023.

\bibitem[Maass(1997)]{maass1997networks}
Wolfgang Maass.
\newblock Networks of spiking neurons: The third generation of neural network models.
\newblock \emph{Neural Networks}, 10\penalty0 (9):\penalty0 1659--1671, 1997.

\bibitem[Peebles and Xie(2023)]{peebles2023dit}
William Peebles and Saining Xie.
\newblock Scalable diffusion models with transformers.
\newblock In \emph{Proceedings of the IEEE/CVF International Conference on Computer Vision (ICCV)}, pages 4195--4205, 2023.

\bibitem[Rombach et~al.(2022)Rombach, Blattmann, Lorenz, Esser, and Ommer]{rombach2022ldm}
Robin Rombach, Andreas Blattmann, Dominik Lorenz, Patrick Esser, and Bj\"orn Ommer.
\newblock High-resolution image synthesis with latent diffusion models.
\newblock In \emph{Proceedings of the IEEE/CVF Conference on Computer Vision and Pattern Recognition (CVPR)}, pages 10684--10695, 2022.

\bibitem[Rosenfeld et~al.(2022)Rosenfeld, Simeone, and Rajendran]{rosenfeld2022hybridgan}
Bleema Rosenfeld, Osvaldo Simeone, and Bipin Rajendran.
\newblock Spiking generative adversarial networks with a neural network discriminator: Local training, bayesian models, and continual meta-learning.
\newblock \emph{IEEE Transactions on Computers}, 71\penalty0 (11):\penalty0 2778--2791, 2022.

\bibitem[Roy et~al.(2019)Roy, Jaiswal, and Panda]{roy2019towards}
Kaushik Roy, Akhilesh Jaiswal, and Priyadarshini Panda.
\newblock Towards spike-based machine intelligence with neuromorphic computing.
\newblock \emph{Nature}, 575\penalty0 (7784):\penalty0 607--617, 2019.

\bibitem[Salimans and Ho(2022)]{salimans2022progressive}
Tim Salimans and Jonathan Ho.
\newblock Progressive distillation for fast sampling of diffusion models.
\newblock In \emph{International Conference on Learning Representations (ICLR)}, 2022.

\bibitem[Shan et~al.(2026)Shan, Ren, Wu, Wei, Zhu, Wang, Zhang, Xiao, Zhang, Shi, et~al.]{shan2026sdtrack}
Yimeng Shan, Zhenbang Ren, Haodi Wu, Wenjie Wei, Rui-Jie Zhu, Shuai Wang, Dehao Zhang, Yichen Xiao, Jieyuan Zhang, Kexin Shi, et~al.
\newblock Sdtrack: A baseline for event-based tracking via spiking neural networks.
\newblock In \emph{Proceedings of the IEEE/CVF Conference on Computer Vision and Pattern Recognition}, pages 36245--36254, 2026.

\bibitem[Song et~al.(2021)Song, Meng, and Ermon]{song2021ddim}
Jiaming Song, Chenlin Meng, and Stefano Ermon.
\newblock Denoising diffusion implicit models.
\newblock In \emph{International Conference on Learning Representations (ICLR)}, 2021.

\bibitem[Song et~al.(2023)Song, Dhariwal, Chen, and Sutskever]{song2023consistency}
Yang Song, Prafulla Dhariwal, Mark Chen, and Ilya Sutskever.
\newblock Consistency models.
\newblock In \emph{Proceedings of the 40th International Conference on Machine Learning}, pages 32211--32252. PMLR, 2023.

\bibitem[Watanabe et~al.(2023)Watanabe, Mukuta, and Harada]{watanabe2023fsddim}
Ryo Watanabe, Yusuke Mukuta, and Tatsuya Harada.
\newblock Fully spiking denoising diffusion implicit models.
\newblock \emph{arXiv preprint arXiv:2312.01742}, 2023.

\bibitem[Wei et~al.(2023)Wei, Zhang, Qu, Belatreche, Zhang, and Chen]{wei2023temporal}
Wenjie Wei, Malu Zhang, Hong Qu, Ammar Belatreche, Jian Zhang, and Hong Chen.
\newblock Temporal-coded spiking neural networks with dynamic firing threshold: Learning with event-driven backpropagation.
\newblock In \emph{2023 IEEE/CVF International Conference on Computer Vision (ICCV)}, pages 10518--10528. IEEE, 2023.

\bibitem[Wei et~al.(2025)Wei, Zhang, Zhou, Belatreche, Shan, Liang, Cao, Zhang, and Yang]{wei2025qp}
Wenjie Wei, Malu Zhang, Zijian Zhou, Ammar Belatreche, Yimeng Shan, Yu Liang, Honglin Cao, Jieyuan Zhang, and Yang Yang.
\newblock Qp-snn: Quantized and pruned spiking neural networks.
\newblock In \emph{International Conference on Learning Representations}, pages 96470--96495, 2025.

\bibitem[Wu et~al.(2019)Wu, Deng, Li, Zhu, Xie, and Shi]{wu2019direct}
Yujie Wu, Lei Deng, Guoqi Li, Jun Zhu, Yuan Xie, and Luping Shi.
\newblock Direct training for spiking neural networks: Faster, larger, better.
\newblock In \emph{Proceedings of the AAAI Conference on Artificial Intelligence}, pages 1311--1318, 2019.

\bibitem[Yang et~al.(2024)Yang, Ma, Yu, Wang, and Li]{yang2024sdit}
Shu Yang, Hanzhi Ma, Chengting Yu, Aili Wang, and Er-Ping Li.
\newblock {SDiT}: Spiking diffusion model with transformer.
\newblock \emph{arXiv preprint arXiv:2402.11588}, 2024.

\bibitem[Yin et~al.(2024{\natexlab{a}})Yin, Gharbi, Park, Zhang, Shechtman, Durand, and Freeman]{yin2024dmd2}
Tianwei Yin, Micha{\"e}l Gharbi, Taesung Park, Richard Zhang, Eli Shechtman, Fredo Durand, and William~T Freeman.
\newblock Improved distribution matching distillation for fast image synthesis.
\newblock \emph{Advances in neural information processing systems}, 37:\penalty0 47455--47487, 2024{\natexlab{a}}.

\bibitem[Yin et~al.(2024{\natexlab{b}})Yin, Gharbi, Zhang, Shechtman, Durand, Freeman, and Park]{yin2024dmd}
Tianwei Yin, Micha{\"e}l Gharbi, Richard Zhang, Eli Shechtman, Fredo Durand, William~T Freeman, and Taesung Park.
\newblock One-step diffusion with distribution matching distillation.
\newblock In \emph{2024 IEEE/CVF Conference on Computer Vision and Pattern Recognition (CVPR)}, pages 6613--6623. IEEE, 2024{\natexlab{b}}.

\bibitem[Zhan et~al.(2023)Zhan, Tao, Xie, Liu, Zhang, Tang, and Yang]{zhan2023esvae}
Qiugang Zhan, Ran Tao, Xiurui Xie, Guisong Liu, Malu Zhang, Huajin Tang, and Yang Yang.
\newblock {ESVAE}: An efficient spiking variational autoencoder with reparameterizable poisson spiking sampling.
\newblock \emph{arXiv preprint arXiv:2310.14839}, 2023.

\bibitem[Zhang et~al.(2021)Zhang, Wang, Wu, Belatreche, Amornpaisannon, Zhang, Miriyala, Qu, Chua, Carlson, et~al.]{zhang2021rectified}
Malu Zhang, Jiadong Wang, Jibin Wu, Ammar Belatreche, Burin Amornpaisannon, Zhixuan Zhang, Venkata Pavan~Kumar Miriyala, Hong Qu, Yansong Chua, Trevor~E Carlson, et~al.
\newblock Rectified linear postsynaptic potential function for backpropagation in deep spiking neural networks.
\newblock \emph{IEEE transactions on neural networks and learning systems}, 33\penalty0 (5):\penalty0 1947--1958, 2021.

\bibitem[Zhang et~al.(2026)Zhang, Wei, Zhou, Liu, Zhang, Belatreche, and Yang]{zhang2026eqspikelm}
Malu Zhang, Wenjie Wei, Zijian Zhou, Wanlong Liu, Jie Zhang, Ammar Belatreche, and Yang Yang.
\newblock Spike-driven lightweight large language model with evolutionary computation.
\newblock \emph{IEEE Transactions on Evolutionary Computation}, 30\penalty0 (4):\penalty0 1333--1346, 2026.

\bibitem[Zhang et~al.(2023)Zhang, Zhang, Wang, Tang, Lao, and Li]{zhang2023slow}
Xueyi Zhang, Chengwei Zhang, Tao Wang, Jun Tang, Songyang Lao, and Haizhou Li.
\newblock Slow-fast time parameter aggregation network for class-incremental lip reading.
\newblock In \emph{Proceedings of the 31st ACM International Conference on Multimedia}, pages 747--756, 2023.

\bibitem[Zhang et~al.(2024)Zhang, Zhang, Lao, Zhao, Tang, Guo, Cai, Yue, and Li]{zhang2024language}
Xueyi Zhang, Chengwei Zhang, Mingrui Lao, Peng Zhao, Jun Tang, Yanming Guo, Siqi Cai, Xianghu Yue, and Haizhou Li.
\newblock Language without borders: A dataset and benchmark for code-switching lip reading.
\newblock \emph{Advances in Neural Information Processing Systems}, 37:\penalty0 30727--30739, 2024.

\bibitem[Zhao et~al.(2024)Zhao, Xu, Xiao, Jia, and Hou]{zhao2024mobilediffusion}
Yang Zhao, Yanwu Xu, Zhisheng Xiao, Haolin Jia, and Tingbo Hou.
\newblock {MobileDiffusion}: Instant text-to-image generation on mobile devices.
\newblock In \emph{European Conference on Computer Vision (ECCV)}, 2024.

\bibitem[Zheng et~al.(2025)Zheng, Li, Zhang, Yu, and Huang]{zheng2025snntracker}
Yajing Zheng, Chengen Li, Jiyuan Zhang, Zhaofei Yu, and Tiejun Huang.
\newblock Snntracker: Online high-speed multi-object tracking with spike camera.
\newblock \emph{IEEE Transactions on Pattern Analysis and Machine Intelligence}, 2025.

\bibitem[Zhou et~al.(2026{\natexlab{a}})Zhou, Yu, Zhou, Zhang, Wang, Zhou, Ma, and Tian]{zhou2023spikingformer}
Chenlin Zhou, Liutao Yu, Zhaokun Zhou, Han Zhang, Jiaqi Wang, Huihui Zhou, Zhengyu Ma, and Yonghong Tian.
\newblock Spikingformer: A key foundation model for spiking neural networks.
\newblock In \emph{Proceedings of the AAAI Conference on Artificial Intelligence}, pages 2236--2244, 2026{\natexlab{a}}.

\bibitem[Zhou et~al.(2026{\natexlab{b}})Zhou, Liang, Cao, Belatreche, Zhang, Wei, Wang, Zhang, Yang, and Li]{zhou2026spe}
Zijian Zhou, Yu Liang, Honglin Cao, Ammar Belatreche, Jieyuan Zhang, Wenjie Wei, Shuai Wang, Malu Zhang, Yang Yang, and Haizhou Li.
\newblock Positional encoding for spiking transformers.
\newblock In \emph{Proceedings of the 43rd International Conference on Machine Learning}, pages 165320--165338. PMLR, 2026{\natexlab{b}}.

\bibitem[Zhou et~al.(2026{\natexlab{c}})Zhou, Wei, Liang, Li, Belatreche, Cao, Wang, Zhang, Yang, and Li]{zhou2026smoothspike}
Zijian Zhou, Wenjie Wei, Yu Liang, Jialin Li, Ammar Belatreche, Honglin Cao, Shuai Wang, Malu Zhang, Yang Yang, and Haizhou Li.
\newblock {SmoothSpike}: Spiking transformer with learnable hadamard transformation.
\newblock In \emph{Proceedings of the 43rd International Conference on Machine Learning}, pages 165991--166008. PMLR, 2026{\natexlab{c}}.

\end{thebibliography}
